\pdfoutput=1

\documentclass[10pt,twocolumn,letterpaper]{article}
\usepackage[pagenumbers]{cvpr} %
\usepackage{placeins}

\usepackage{times}
\usepackage{epsfig}
\usepackage{graphicx}
\usepackage{amsmath}
\usepackage{amssymb}
\usepackage{xcolor}
\usepackage{graphicx}
\usepackage{microtype}
\usepackage{booktabs}
\usepackage{multirow}
\usepackage{booktabs}
\usepackage{graphicx}
\usepackage{float}
\usepackage{amsthm}
\usepackage[table]{xcolor}
\usepackage{tcolorbox}
\usepackage{fontawesome5}
\newtheorem{theorem}{Theorem}

\theoremstyle{definition}

\usepackage{cuted}
\usepackage{caption}
\usepackage{algorithm}
\usepackage{algpseudocode}
\usepackage{booktabs}

\usepackage{amsmath,amssymb,amsthm,mathtools}

\newcommand{\our}{\textsc{RPBT}}
\newcommand{\ourform}{Relative Pairwise Bradley--Terry}

\usepackage{xcolor}
\definecolor{vinay}{RGB}{255,10,10}



\newcommand{\papertitle}{Learning from Relative Difficulty: Reducing the Sample–Noise Confound in Diffusion Models}

\definecolor{cvprblue}{rgb}{0.21,0.49,0.74}
\usepackage[pagebackref,breaklinks,colorlinks,allcolors=cvprblue]{hyperref}

\def\confName{CVPR}
\def\confYear{2027}

\title{\papertitle}

\author{Aryan Das$^{1}$ \quad Surjo Dey$^{2}$ \quad Koushik Biswas$^{3}$ \quad Shubham Kumar Nigam$^{4}$\\
Arnab Bhattacharya$^{1}$ \quad Vinay Kumar Verma$^{1}$\\[0.3em]
{\normalsize $^{1}$Indian Institute of Technology Kanpur, India \quad $^{2}$Rajiv Gandhi Institute of Petroleum Technology, India}\\
{\normalsize $^{3}$Indraprastha Institute of Information Technology Delhi, India \quad $^{4}$University of Birmingham Dubai, UAE}}

\begin{document}

\maketitle

\begin{abstract}

Diffusion and flow matching models are trained using an absolute objective, where each sample's prediction is compared with its own regression target and the batch loss is the average of these errors. However, this objective does not capture how difficult one sample is relative to another. In diffusion training, the error also depends on the sampled noise level, so a high loss may reflect a challenging noise condition rather than a difficult sample. We find that, under matched noise conditions, relative differences in prompt or sample difficulty provide a clearer and more fine-grained training signal. Motivated by this observation, we introduce \ourform{} (\our{}), which adds a relative pairwise loss to the standard objective. We randomly pair samples within each minibatch, assigning both samples the same timestep but independent noise. For each pair, we compute the difference between their flow matching errors and normalize it by their average. The lower-error sample serves as a detached reference, while a Bradley--Terry-inspired logistic comparison emphasizes pairs with similar errors and gradually saturates as their gap grows, preventing large differences from dominating training. A single mixing coefficient balances the absolute and relative terms. Since \our{} operates directly on per-sample scalar losses, it can be applied to different prediction targets, architectures, and timestep-weighting schemes without changing the model or training pipeline. The proposed method adds only $O(n)$ overhead and requires no additional forward passes. Experiments across 3 models and 5 datasets show that \our{} consistently improves FID, CLIP score and LPIPS over standard absolute-loss training.
\end{abstract}
\vspace{-4mm}
\section{Introduction}
\label{sec:intro}

\begin{figure*}[t]
    \centering
    \includegraphics[width=\linewidth]{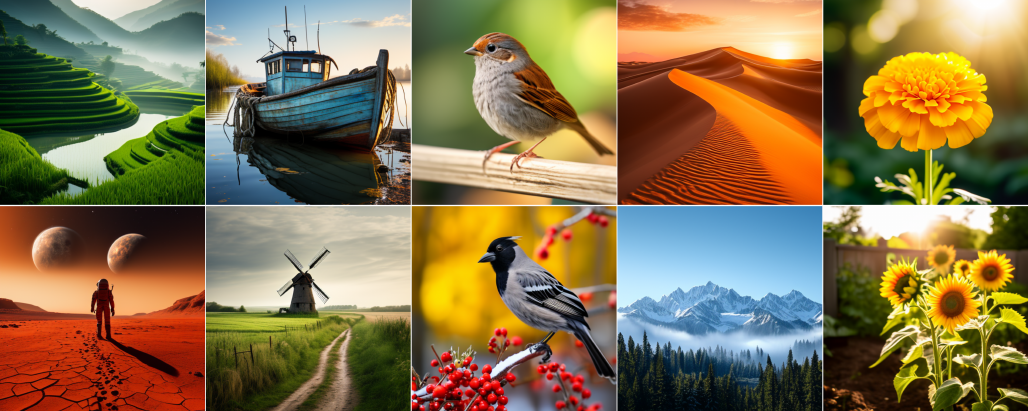}
    \caption{Qualitative image generations using the proposed \our{} loss on the SANA 1.6B architecture.}
    \label{fig:teaser}
\end{figure*}

Image generation has advanced significantly with the development of diffusion models~\cite{ho2020ddpm,song2021score}, which learn to generate images by reversing a progressive noising process. Further advances in flow matching~\cite{lipman2023flow,liu2023rectified} have introduced a complementary framework for learning continuous transformations between probability distributions. These developments have improved image quality and controllability, while the increasing scale of generative models has made training efficiency an important research direction. Existing studies have explored several aspects of the training process, including prediction targets such as noise, clean data, and velocity~\cite{ho2020ddpm,karras2022edm,salimans2022progressive,li2025jit}, model architectures~\cite{peebles2023dit,rombach2022ldm}, and noise scheduling strategies~\cite{nichol2021improved,karras2022edm}. Additional research has investigated efficient sampling methods to reduce inference costs~\cite{song2021score,salimans2022progressive}. Despite these advances, the training objective itself has remained absolute. The loss of each instance is measured only against its own regression target, and the batch objective is their mean. Such an objective cannot express the relative difficulty i.e. how the prediction error of one instance compares with that of another instance under similar conditions. Therefore we ask the question:

\begin{tcolorbox}[
colback=blue!6, colframe=blue!55!black,
boxrule=0.8pt, arc=3mm, left=0.5mm,
right=0.5mm, top=0.5mm, bottom=0.5mm
]
\centering
\textit{\textbf{{
How can diffusion models learn not only from absolute prediction errors but also from the relative complexity of samples or prompts under matched noise conditions?
}}}
\end{tcolorbox}

Answering this question requires separating two sources of prediction error. In diffusion training, the error of an instance depends jointly on the input and on the sampled noise condition, so an absolute loss mixes the difficulty of the input with the difficulty of the noise level. Existing approaches refine this absolute objective without changing its pointwise nature. P2 weighting~\cite{choi2022p2}, Min-SNR weighting~\cite{hang2023minsnr}, and logit normal timestep sampling~\cite{esser2024sd3} reshape the absolute loss across noise levels through predefined functions of the noise schedule, treating all inputs at a given level identically. Hard example mining methods such as OHEM~\cite{shrivastava2016ohem} and focal loss~\cite{lin2017focal}, developed for object detection, transform the absolute loss of each example, which in diffusion inherits the same entanglement with the noise level. In all of these methods, every instance is still evaluated in isolation. The distinction between pointwise and pairwise objectives is well established in learning to rank, where pairwise objectives such as RankNet~\cite{burges2005ranknet} learn from comparisons between items rather than from targets for each item. Diffusion-DPO~\cite{wallace2024diffusiondpo} brings such comparisons to diffusion alignment using human preference labels (\S\ref{sec:related}), while the standard training objective still evaluates each instance on its own.

\textit{We argue that diffusion models can learn by combining the absolute loss of each sample with a relative loss between samples evaluated at the same noise level.} An absolute loss measures how far a prediction is from its target, but it does not tell us whether that error is high for the chosen noise level. By comparing two samples at the same timestep, we can control for the noise level and identify differences in their relative difficulty. Based on this idea, we introduce \ourform{} (\our{}), which adds a pairwise relative loss to the standard absolute objective. During training, we randomly divide each minibatch into disjoint pairs. Samples within a pair share the same timestep but receive independent noise. We define the relative loss using the difference between their prediction errors, divided by the average error. This normalization makes the comparison unchanged if both errors are scaled by the same factor. The sample with the lower error provides a detached reference, encouraging the model to reduce the larger error toward its partner's value. In this way, each sample is evaluated not only against its regression target but also against another sample under a matched noise condition.

Inspired by the Bradley--Terry comparison model~\cite{bradley1952rank}, \our{} uses a logistic function with temperature $\tau$ to compare the normalized errors of two samples. This gives more importance to pairs with similar errors, while reducing the influence of pairs with large differences, including outliers. Since both samples share the same timestep, their common timestep weight cancels out during normalization. This allows \our{} to work with different timestep weighting and sampling schemes, prediction targets, and model architectures. For each pair, the sample with the lower error serves as a fixed reference, while the relative loss encourages the model to reduce the higher error. We combine this with the standard absolute loss to ensure that every sample still learns from its own regression target. A mixing coefficient $\lambda$ controls the balance between the two losses. Since \our{} works directly with scalar losses, it adds only $O(n)$ overhead without requiring additional forward passes, sorting, or memory banks. It can therefore be easily added to existing diffusion training methods. Our key contributions are:

\begin{itemize}[leftmargin=*]
    \setlength{\itemsep}{3pt}

    \item We introduce the \ourform{} (\our{}) loss, a relative pairwise loss for diffusion and flow matching training. By comparing normalized prediction errors between instances that share a timestep, \our{} measures each instance against a peer under identical noise conditions, complementing the pointwise absolute objective.

    \item We analyze how the relative loss shapes the training signal. We show that its contribution is bounded with respect to the absolute objective, that it saturates for widely separated pairs, and that it is invariant to a common rescaling of the paired losses, including a shared timestep weight.

    \item We demonstrate the effectiveness of \our{} across multiple text-to-image architectures and datasets, where it improves image fidelity over the standard absolute objective.

\end{itemize}

\section{Methodology}
\label{sec:method}

\begin{figure*}[t]
    \centering
    \includegraphics[width=\linewidth]{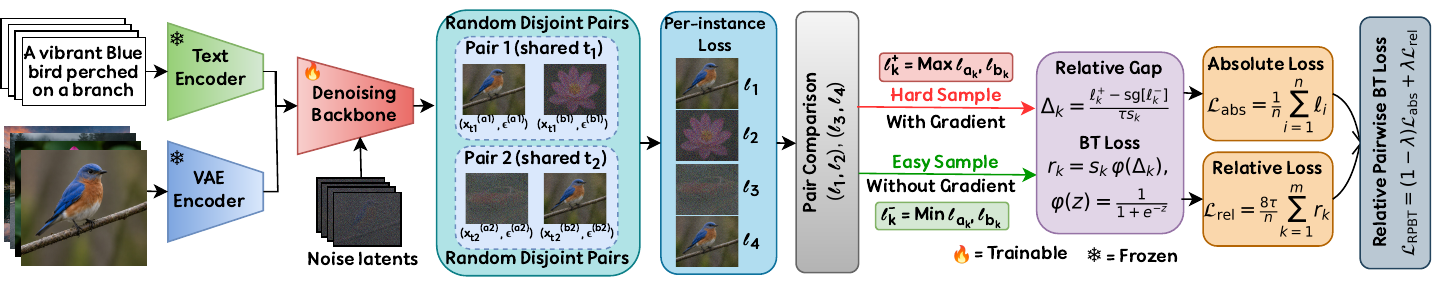}
    \caption{Overview of \our{}. A minibatch is randomly partitioned into disjoint pairs whose members share a sampled timestep $t_k$ but receive independent noise realizations. The denoising backbone produces a per-instance loss $\ell_i$ for each sample. Within each pair, the higher loss $\ell^{+}_k$ (hard sample) receives the gradient, while the lower loss $\ell^{-}_k$ (easy sample) is a detached reference. Their gap is normalized by the pair average to give the relative gap $\Delta_k$, which is passed through a logistic function $\varphi$ to form the relative loss $\mathcal{L}_{\mathrm{rel}}$. The per-instance losses are also averaged into the absolute loss $\mathcal{L}_{\mathrm{abs}}$. The final objective $\mathcal{L}_{\mathrm{RPBT}}$ mixes the two with coefficient $\lambda$.}
    \label{fig:method}
    \vspace{-4mm}
\end{figure*}

The standard diffusion objective is absolute and pointwise. The loss of each instance is measured only against its own regression target, and the batch objective is their mean. \our{} augments this objective with a relative loss defined between instances. Comparing instances directly is not straightforward, since prediction errors also depend on the sampled noise level and on the overall loss scale. \our{} addresses this through three principles, namely \textbf{(a)} \emph{matched timestep pairing}, so that compared instances share a noise level, \textbf{(b)} a \emph{normalized relative gap}, so that the comparison is invariant to a common change in loss scale, and \textbf{(c)} a \emph{bounded logistic comparison}, so that the relative loss is most sensitive when paired errors are close and saturates when they are far apart. The final objective combines the absolute and relative losses through a single mixing coefficient.

\subsection{Problem Formulation}
\label{sec:background}

Let $\mathbf{x}_0^{(i)}$ denote the clean representation of instance $i$, either in the original data space or an encoded latent space, and let $c_i$ denote its conditioning information. In conditional flow matching~\cite{lipman2023flow,liu2023rectified}, a timestep $t\in[0,1]$ and a Gaussian noise sample $\boldsymbol\epsilon\sim\mathcal N(\mathbf 0,\mathbf I)$ define, along a linear interpolation path, the noisy input and target velocity. Omitting the instance index for clarity, these are
\begin{equation}
\begin{aligned}
    \mathbf{x}_t&=(1-t)\mathbf{x}_0+t\boldsymbol\epsilon,
    \qquad
    \mathbf{u}_t=\boldsymbol\epsilon-\mathbf{x}_0.
\end{aligned}
\label{eq:rpbt_noisy_input}
\end{equation}
The prediction model $f_\theta$ takes $(\mathbf{x}_t,t,c)$ and predicts $\mathbf{u}_t$, where $\theta$ denotes its trainable parameters. Although velocity prediction establishes our notation, \our{} operates only on scalar prediction losses and can also be used with other prediction targets. For each instance $i$, the corresponding timestep, noise draw, noisy input, and target are denoted by $t_i$, $\boldsymbol\epsilon^{(i)}$, $\mathbf{x}_{t_i}^{(i)}$, and $\mathbf{u}_{t_i}^{(i)}$, respectively. For a minibatch of $n$ instances, the absolute loss of instance $i$ and the absolute objective are
\begin{align}
    &\ell_i(\theta)
    =\frac{\omega(t_i)}{d}\bigl\|
    f_\theta(\mathbf{x}_{t_i}^{(i)},t_i,c_i)
    -\mathbf{u}_{t_i}^{(i)}\bigr\|_2^2,
    \label{eq:persample}\\
    &\mathcal L_{\mathrm{abs}}(\theta)
    =\frac{1}{n}\sum_{i=1}^{n}\ell_i(\theta),
    \label{eq:mean}
\end{align}
where $d$ is the number of predicted scalar elements and $\omega(t_i)\ge 0$ is an optional timestep weight, set to one when no weighting is used. This objective is pointwise, since each $\ell_i$ depends only on instance $i$ and its own target, and its gradient assigns every $\nabla_\theta\ell_i$ the coefficient $1/n$. \our{} keeps the prediction target and the absolute loss unchanged, and adds a relative loss defined between instances.

\subsection{Relative Loss Between Paired Instances}
\label{sec:relative}
\label{sec:rpbt_comparisons}

\S~\ref{sec:background} defined the absolute loss of each instance. We now define a relative loss between instances. A direct comparison of absolute losses is confounded by differences in timestep and in numerical loss scale, so we construct the comparison in two steps.

\vspace{2mm}
\noindent\textbf{\textbullet\ Matching the noise condition.}
Absolute losses depend on the sampled noise condition, so a larger error does not necessarily indicate a more difficult input. We partition an even local minibatch of $n=2m$ instances into $m$ disjoint pairs $(a_k,b_k)=(\pi_{2k-1},\pi_{2k})$, for $k=1,\ldots,m$, where $\pi=(\pi_1,\ldots,\pi_n)$ is a uniformly random permutation of instance indices. The integers $a_k$ and $b_k$ identify the two instances in pair $k$. Let $q(t)$ denote the training timestep distribution. For each pair, we independently draw $t_k\sim q(t)$ and assign $t_{a_k}=t_{b_k}=t_k$, while sampling the two noise realizations independently. Thus, each instance participates in exactly one comparison under a shared timestep, and its marginal timestep distribution remains $q(t)$. Differences in image content and noise realizations still affect the losses, so the comparison reflects observed prediction errors rather than an intrinsic ranking of image difficulty.

\vspace{2mm}
\noindent\textbf{\textbullet\ Normalizing the gap.}
Even at a shared timestep, absolute losses may differ in magnitude across pairs and training objectives, so the same raw difference may correspond to different relative errors. Let $\ell_{a_k}$ and $\ell_{b_k}$ denote the absolute losses defined in Eq.~\eqref{eq:persample} for indices $a_k$ and $b_k$. We write $\ell_k^+=\max(\ell_{a_k},\ell_{b_k})$ and $\ell_k^-=\min(\ell_{a_k},\ell_{b_k})$ for the higher and lower absolute losses in pair $k$. We define the relative loss gap by normalizing their difference with the average loss of the pair,
\begin{equation}
\begin{aligned}
    &s_k
    =\max\!\left\{
        \operatorname{sg}\!\left[\frac{\ell_{a_k}+\ell_{b_k}}{2}\right],
        \delta\right\},\\
    &\Delta_k
    =\frac{\ell_k^+-\operatorname{sg}[\ell_k^-]}{\tau s_k},
    \qquad \tau>0.
\end{aligned}
\label{eq:rpbt_gap}
\end{equation}
Here $\operatorname{sg}[\cdot]$ denotes the stop gradient operator, $\delta>0$ prevents division by zero, $s_k$ is the detached normalization scale, and $\tau$ controls the sensitivity of the comparison. Detaching $s_k$ removes the gradient of the denominator, and detaching $\ell_k^-$ makes the lower loss a fixed reference, so the relative loss cannot be reduced by increasing the lower error. When both the original and rescaled pair averages exceed $\delta$, multiplying both losses by the same positive constant leaves $\Delta_k$ unchanged, and therefore leaves the relative loss defined below unchanged. A strictly positive timestep weight shared by both members of a pair therefore cancels from the comparison under the same condition. Since the losses are nonnegative and $s_k$ is at least their average, $0\le\Delta_k\le 2/\tau$.

\subsection{Objective Function}
\label{sec:pairwise_bt}

We now turn the relative loss gap into a relative loss. Inspired by the Bradley--Terry comparison model~\cite{bradley1952rank}, which expresses the outcome of a comparison as a logistic function of a score difference, we use $\varphi(z)=(1+e^{-z})^{-1}$ as a comparison surrogate rather than a likelihood fitting objective. The relative loss of pair $k$ is
\begin{equation}
    r_k=s_k\,\varphi(\Delta_k).
\label{eq:rpbt_pair_loss}
\end{equation}
The derivative $\varphi'(z)=\varphi(z)[1-\varphi(z)]$ is largest at zero and decreases for positive arguments. The relative loss is therefore most sensitive when the two errors in a pair are close, where their ordering is least settled, and saturates as the gap widens. The outer factor $s_k$ keeps $r_k$ on the scale of the absolute losses. Since the lower loss and the normalization scale are detached, differentiating $r_k$ with respect to the higher loss gives
\begin{equation}
\begin{aligned}
\frac{\partial r_k}{\partial\ell_k^+}
=s_k\varphi'(\Delta_k)\frac{1}{\tau s_k}
=\frac{\varphi'(\Delta_k)}{\tau},
\end{aligned}
\label{eq:rpbt_pair_derivative}
\end{equation}
so $s_k$ cancels the inverse normalization scale, and the sensitivity of $r_k$ depends only on the relative loss gap.

To combine the relative and absolute losses on a common scale, consider the averaged relative loss $\widetilde{\mathcal L}_{\mathrm{rel}}=(\gamma/m)\sum_{k=1}^{m}r_k$, with $\gamma>0$. We calibrate $\gamma$ so that, as all relative loss gaps approach zero, the total sensitivity of $\widetilde{\mathcal L}_{\mathrm{rel}}$ to the instance losses equals one, matching the absolute objective, whose coefficients $1/n$ sum to one. Since $\varphi'(0)=1/4$,
\begin{equation}
    \frac{\gamma}{m\tau}\sum_{k=1}^{m}\varphi'(0)
    =\frac{\gamma}{4\tau}=1
    \quad\Longrightarrow\quad \gamma=4\tau.
\label{eq:rpbt_normalization}
\end{equation}
Substituting $\gamma=4\tau$ and $m=n/2$ gives the relative objective, which we combine with the absolute objective,
\begin{equation}
\boxed{\begin{aligned}
    \mathcal L_{\mathrm{rel}}(\theta)
        &=\frac{8\tau}{n}\sum_{k=1}^{m}r_k,\\
    \mathcal L_{\mathrm{RPBT}}(\theta)
        &=(1-\lambda)\mathcal L_{\mathrm{abs}}(\theta)
          +\lambda\mathcal L_{\mathrm{rel}}(\theta).
\end{aligned}}
\label{eq:rpbt_full}
\end{equation}
The mixing coefficient $\lambda\in[0,1]$ balances the absolute and relative losses. The absolute term acts as an anchor, since the reference member of each pair receives no signal from the relative term, and it keeps every instance tied to its regression target when $\lambda<1$. At $\lambda=0$, the objective reduces exactly to the absolute objective, although the batch still uses matched timestep sampling, and at $\lambda=1$, only the relative objective remains. The calibration matches the \emph{sum of scalar coefficients} in the limit of nearly equal losses, not the norms of the resulting parameter gradients.

\subsection{Induced Gradient and Training}
\label{sec:properties}

\begin{algorithm}[t]
\caption{Training with \our{}}
\label{alg:rpbt_training}
\begin{algorithmic}[1]
\Require Dataset $\mathcal D$, $f_\theta$, $q(t)$, $\omega(t)$, $n=2m$, $d$, $\tau>0$, $\lambda\in[0,1]$, $\delta>0$
\For{each minibatch $\mathcal B$ of $n$ instances from $\mathcal D$}
    \State $\pi\gets\operatorname{RandPerm}(n)$
    \State $(a_k,b_k)\gets(\pi_{2k-1},\pi_{2k})$, $\forall k$
    \State $t_k\sim q(t)$, $\forall k$
    \State $t_{a_k},t_{b_k}\gets t_k$, $\forall k$ \Comment{Matched timesteps}
    \State $\boldsymbol\epsilon^{(i)}\sim\mathcal N(\mathbf0,\mathbf I)$, $\forall i$
    \State $\mathbf{x}_{t_i}^{(i)}\gets(1-t_i)\mathbf{x}_0^{(i)}+t_i\boldsymbol\epsilon^{(i)}$
    \State $\mathbf{u}_{t_i}^{(i)}\gets\boldsymbol\epsilon^{(i)}-\mathbf{x}_0^{(i)}$
    \State $\hat{\mathbf u}_i\gets f_\theta(\mathbf{x}_{t_i}^{(i)},t_i,c_i)$
    \State $\ell_i\gets\frac{\omega(t_i)}{d}\|\hat{\mathbf u}_i-\mathbf u_{t_i}^{(i)}\|_2^2$, $\forall i$ \Comment{Absolute losses}
    \State $\ell_k^+\gets\max(\ell_{a_k},\ell_{b_k})$, $\ell_k^-\gets\min(\ell_{a_k},\ell_{b_k})$
    \State $s_k\gets\max\!\left(\operatorname{sg}\!\left[\frac{\ell_{a_k}+\ell_{b_k}}2\right],\delta\right)$
    \State $\Delta_k\gets\frac{\ell_k^+-\operatorname{sg}[\ell_k^-]}{\tau s_k}$, $\forall k$ \Comment{Relative loss gaps}
    \State $r_k\gets s_k\varphi(\Delta_k)$, $\forall k$ \Comment{Relative losses}
    \State $\mathcal L_{\mathrm{abs}}\gets\frac1n\sum_{i=1}^n\ell_i$ \Comment{Absolute objective}
    \State $\mathcal L_{\mathrm{rel}}\gets\frac{8\tau}{n}\sum_{k=1}^m r_k$ \Comment{Relative objective}
    \State $\mathcal L_{\mathrm{RPBT}}\gets(1-\lambda)\mathcal L_{\mathrm{abs}}+\lambda\mathcal L_{\mathrm{rel}}$
    \State $\theta\gets\operatorname{OptimizerStep}(\theta,\nabla_\theta\mathcal L_{\mathrm{RPBT}})$
\EndFor
\end{algorithmic}
\end{algorithm}

As with any pairwise objective, such as RankNet~\cite{burges2005ranknet}, the gradient of the relative loss decomposes into terms for individual instances. The resulting coefficients are not assigned to instances directly, but are determined by the relative loss gap of each pair. Define the pair sensitivity $w_k=4\varphi(\Delta_k)[1-\varphi(\Delta_k)]$, where $0<w_k\le1$ for finite gaps. For distinct losses in each pair, differentiating Eq.~\eqref{eq:rpbt_full} under the stop gradient convention gives
\begin{equation}
\begin{aligned}
\nabla_\theta\mathcal L_{\mathrm{RPBT}}
={}&\frac{1-\lambda}{n}\sum_{i=1}^{n}\nabla_\theta\ell_i
+\frac{2\lambda}{n}\sum_{k=1}^{m}w_k\nabla_\theta\ell_k^+.
\end{aligned}
\label{eq:grad}
\end{equation}
The first term comes from the absolute objective, and the second from the relative objective, which acts only on the higher loss of each pair, scaled by its pair sensitivity. The coefficients for the members with the higher and lower loss in pair $k$ are
\begin{equation}
    \beta_k^+=\frac{1-\lambda+2\lambda w_k}{n},
    \qquad \beta_k^-=\frac{1-\lambda}{n}.
\label{eq:rpbt_coefficients}
\end{equation}

\noindent\textbf{\textbullet\ Bounded contribution.}
Because $0<w_k\le1$ and $0\le\lambda\le1$, the coefficient $\beta_i$ of every instance, equal to $\beta_k^+$ or $\beta_k^-$ according to its role in its pair, satisfies
\begin{equation}
\boxed{\frac{1-\lambda}{n}\le\beta_i\le\frac{1+\lambda}{n}.}
\label{eq:rpbt_bounds}
\end{equation}
The lower bound is the coefficient retained through the absolute objective, and the upper bound limits the coefficient of the member with the higher loss. For $\lambda>0$ and distinct losses, the member with the higher loss receives a larger coefficient than its partner, although this coefficient need not exceed the coefficient $1/n$ of the absolute objective. These are bounds on scalar coefficients, not on the norms of parameter gradients.

\noindent\textbf{\textbullet\ Saturation for widely separated pairs.}
The pair sensitivity $w_k$ is maximal for a vanishing relative loss gap and decreases as the gap grows, so the relative loss contributes less to pairs whose errors are already clearly separated. The coefficients also satisfy
\begin{equation}
\sum_{k=1}^{m}(\beta_k^++\beta_k^-)
=1-\lambda+\frac{\lambda}{m}\sum_{k=1}^{m}w_k\le1.
\label{eq:rpbt_total_weight}
\end{equation}
Thus, \our{} changes the coefficients within each pair and can reduce their total. Because $\Delta_k\le2/\tau$, the pair sensitivity remains strictly positive for finite $\tau$, so widely separated pairs are attenuated rather than excluded. The coefficient sum should not be interpreted as the norm of an optimizer update.

Algorithm~\ref{alg:rpbt_training} summarizes the training procedure. Random pairing, matched timestep assignment, and the relative loss each require $O(n)$ additional operations, without an extra evaluation of the prediction model, global sorting, or a memory bank.

\makeatletter
\@ifundefined{theorem}{\newtheorem{theorem}{Theorem}}{}
\@ifundefined{proposition}{\newtheorem{proposition}{Proposition}}{}
\makeatother

\section{Theoretical Analysis}
\label{sec:rpbt_theory}

We analyze the coefficients induced by the relative loss, its consistency with the ordering of instances under matched timesteps, and the anchoring role of the absolute objective. Proofs are given in Appendix~\ref{sec:rpbt_proofs}.

\noindent\textbf{Setting.}
We use the notation of \S~\ref{sec:method}, with $n=2m$ instances in disjoint pairs, $0\le\lambda\le1$, $\tau>0$, and floor $\delta>0$, and assume that paired losses are distinct almost surely. For fixed $\theta$ and a clean instance $(\mathbf x_0^{(i)},c_i)$, let $L_i(t)$ denote its random absolute loss at timestep $t$, given by Eq.~\eqref{eq:persample} with a fresh noise draw, and let
\begin{equation}
    \mathbf v^{\mathrm{FM}}(\mathbf x,t,c)=\mathbb E[\mathbf u_t\mid\mathbf x_t=\mathbf x,t,c]
    \label{eq:thm_vfm}
\end{equation}
be the population minimizer of the flow matching mean squared error.

\begin{proposition}[Bounded coefficients induced by the relative loss]
\label{prop:rpbt_allocation}
For distinct paired losses, the gradient of $\mathcal L_{\mathrm{RPBT}}$ is given by Eq.~\eqref{eq:grad}, with
\begin{equation}
\begin{aligned}
   w_k\in\bigl[\operatorname{sech}^{2}&(1/\tau),1\bigr],
    \qquad \beta_k^+-\beta_k^- = \frac{2\lambda w_k}{n},\\
    &\frac{1-\lambda}{n}=\beta_k^-\le\beta_k^+\le\frac{1+\lambda}{n}.
\end{aligned}
\label{eq:thm_alloc}
\end{equation}
The pair sensitivity $w_k$ decreases strictly in $\Delta_k>0$, and $\Delta_k$ and $w_k$ are invariant to a common positive rescaling of both paired losses while the floor $\delta$ is inactive. With $\beta_i$ the coefficient of instance $i$,
\begin{equation}
    1-\lambda+\lambda\operatorname{sech}^{2}(1/\tau)\le\sum_{i=1}^{n}\beta_i\le1.
    \label{eq:thm_total_bound}
\end{equation}
\end{proposition}

\begin{proposition}[Ordering consistency of the relative loss]
\label{prop:rpbt_routing}
Fix $\theta$ and the clean instances, and call an instance \emph{active} when its absolute loss exceeds that of its partner, so that it receives the gradient of the relative loss. Suppose that for almost every $t$ under $q$, $\Pr[L_i(t)>y\mid t]\ge\Pr[L_j(t)>y\mid t]$ for all $y$, the losses are conditionally independent across instances given $t$, and their conditional distributions are continuous. Under uniform disjoint pairing with a shared timestep per pair,
\begin{equation}
    \Pr(i\text{ is active})\ge\Pr(j\text{ is active}).
    \label{eq:thm_routing}
\end{equation}
This concerns how often an instance is active, not the size of its coefficient.
\end{proposition}

\begin{theorem}[Anchoring by the absolute objective]
\label{thm:rpbt_deviation}
Suppose clean instances are i.i.d., the predictor ranges over all measurable functions, $\omega(t)>0$ almost surely under $q$, $0\le\lambda<1$, the target has a finite first moment, and the expected first variations are finite. If $f^\star$ is stationary for the expected stop gradient update of \our{}, then for almost every $(\mathbf x,t,c)$, with arguments omitted,
\begin{equation}
    \bigl\|f^\star-\mathbf v^{\mathrm{FM}}\bigr\|_2
    \le\frac{\lambda}{1-\lambda}\,
    \mathbb E\bigl[\|\mathbf u_t-\mathbf v^{\mathrm{FM}}\|_2\mid\mathbf x_t=\mathbf x,t,c\bigr].
\label{eq:thm_deviation}
\end{equation}
In particular, $f^\star=\mathbf v^{\mathrm{FM}}$ at $\lambda=0$ and wherever $\mathbf u_t$ is determined by $(\mathbf x_t,t,c)$.
\end{theorem}

\noindent\textbf{Implications.}
The relative loss induces bounded coefficients set by the gap of each pair, with a total no larger than that of the absolute objective (Proposition~\ref{prop:rpbt_allocation}). Under matched timesteps, it acts more often on instances whose errors are systematically larger at the same noise level (Proposition~\ref{prop:rpbt_routing}). The absolute objective anchors every stationary solution within $\lambda/(1-\lambda)$ times the conditional spread of the target from the flow matching field (Theorem~\ref{thm:rpbt_deviation}). These results give no convergence rate and do not assume stochastic ordering for arbitrary examples.

\section{Experiments}
We evaluate the generality and effectiveness of \our{} on 3 models and 5 benchmarks.

\begin{table*}[t]
\centering
\small
\caption{Quantitative results on $512\times512$ resolution datasets.
Best values per metric are highlighted in green. Each value is the mean over 3 seeds. Models trained on MultiGen-20M are evaluated on the COCO 2017 validation set, and models trained on COCO on their own validation split.}
\label{tab:results_large}
\vspace{-1mm}

\setlength{\tabcolsep}{2.5pt}
\renewcommand{\arraystretch}{1.1}

\resizebox{\textwidth}{!}{%
\begin{tabular}{l|l|ccc|ccc|ccc|ccc|ccc}
\toprule

\multirow{2}{*}{\textbf{Model}} &
\multirow{2}{*}{\textbf{Method}}
& \multicolumn{3}{c|}{\textbf{COCO (2017)}}
& \multicolumn{3}{c|}{\textbf{MultiGen-20M}}
& \multicolumn{3}{c|}{\textbf{Flickr8k}}
& \multicolumn{3}{c|}{\textbf{CUB-200}}
& \multicolumn{3}{c}{\textbf{Oxford Flowers}} \\

\cmidrule(lr){3-5}
\cmidrule(lr){6-8}
\cmidrule(lr){9-11}
\cmidrule(lr){12-14}
\cmidrule(lr){15-17}

&
& \textbf{FID}$\downarrow$
& \textbf{CLIP}$\uparrow$
& \textbf{LPIPS}$\downarrow$
& \textbf{FID}$\downarrow$
& \textbf{CLIP}$\uparrow$
& \textbf{LPIPS}$\downarrow$
& \textbf{FID}$\downarrow$
& \textbf{CLIP}$\uparrow$
& \textbf{LPIPS}$\downarrow$
& \textbf{FID}$\downarrow$
& \textbf{CLIP}$\uparrow$
& \textbf{LPIPS}$\downarrow$
& \textbf{FID}$\downarrow$
& \textbf{CLIP}$\uparrow$
& \textbf{LPIPS}$\downarrow$ \\

\midrule

\multirow{5}{*}{\textbf{SANA (1.6B)}}
& Base
& 26.51 & 26.43 & 0.7414
& 26.42 & 26.24 & 0.7540
& 27.23 & 28.47 & 0.7338
& 21.61 & 26.00 & 0.7751
& 33.10 & 26.35 & 0.7896 \\

& SpeeD
& 25.38 & 26.83 & 0.7409
& 26.12 & 26.28 & 0.7556
& 26.88 & 28.51 & 0.7325
& 21.51 & 26.29 & 0.7753
& 32.06 & 26.55 & 0.7781 \\

& Temporal Diff
& 26.38 & 26.88 & 0.7407
& 26.30 & 26.28 & 0.7537
& 26.87 & 28.86 & 0.7324
& 20.73 & 26.23 & 0.7766
& 33.12 & 26.55 & 0.7800 \\

& SRA
& 26.90 & 26.33 & 0.7460
& 26.05 & 25.90 & 0.7553
& 26.89 & 28.80 & 0.7342
& 20.77 & 26.21 & 0.7721
& 32.76 & 26.38 & 0.7780 \\

& \textbf{\our{}}
& \cellcolor{green!15}24.59
& \cellcolor{green!15}26.93
& \cellcolor{green!15}0.7396
& \cellcolor{green!15}25.52
& \cellcolor{green!15}26.35
& \cellcolor{green!15}0.7523
& \cellcolor{green!15}26.08
& \cellcolor{green!15}28.94
& \cellcolor{green!15}0.7316
& \cellcolor{green!15}19.73
& \cellcolor{green!15}26.57
& \cellcolor{green!15}0.7709
& \cellcolor{green!15}30.97
& \cellcolor{green!15}26.67
& \cellcolor{green!15}0.7732 \\

\midrule

\multirow{5}{*}{\textbf{SANA (0.6B)}}
& Base
& 31.61 & 26.81 & 0.7407
& 31.90 & 26.67 & 0.7494
& 28.81 & 28.55 & 0.7350
& 26.07 & 26.38 & 0.7809
& 30.63 & 26.41 & 0.7806 \\

& SpeeD
& 31.46 & 27.05 & 0.7410
& 31.56 & 26.69 & 0.7487
& 28.43 & 28.50 & 0.7311
& 25.98 & 26.58 & 0.7612
& 32.04 & 26.53 & 0.7752 \\

& Temporal Diff
& 31.27 & 27.03 & 0.7425
& 31.68 & 26.66 & 0.7500
& 28.65 & 28.53 & 0.7331
& 26.19 & 26.53 & 0.7772
& 33.13 & 26.61 & 0.7737 \\

& SRA
& 31.25 & 26.91 & 0.7399
& 31.61 & 26.54 & 0.7475
& 28.87 & 28.20 & 0.7316
& 24.93 & 26.58 & 0.7731
& 29.71 & 26.53 & 0.7750 \\

& \textbf{\our{}}
& \cellcolor{green!15}30.55
& \cellcolor{green!15}27.16
& \cellcolor{green!15}0.7393
& \cellcolor{green!15}30.11
& \cellcolor{green!15}26.76
& \cellcolor{green!15}0.7451
& \cellcolor{green!15}27.59
& \cellcolor{green!15}28.69
& \cellcolor{green!15}0.7302
& \cellcolor{green!15}23.53
& \cellcolor{green!15}26.61
& \cellcolor{green!15}0.7605
& \cellcolor{green!15}27.04
& \cellcolor{green!15}26.89
& \cellcolor{green!15}0.7601 \\

\midrule

\multirow{5}{*}{\textbf{SD 3 Medium}}
& Base
& 26.40 & 26.68 & 0.7781
& 28.69 & 26.43 & 0.7885
& 28.97 & 27.98 & 0.7426
& 21.53 & 25.82 & 0.7686
& 33.41 & 26.24 & 0.7453 \\

& SpeeD
& 26.43 & 26.77 & 0.7765
& 28.28 & 26.43 & 0.7881
& 28.44 & 28.09 & 0.7403
& 20.78 & 25.84 & 0.7653
& 32.30 & 26.28 & 0.7448 \\

& Temporal Diff
& 26.24 & 26.78 & 0.7775
& 28.61 & 26.45 & 0.7878
& 28.56 & 28.00 & 0.7397
& 20.87 & 25.88 & 0.7649
& 32.09 & 26.34 & 0.7445 \\

& SRA
& 26.70 & 26.72 & 0.7774
& 28.45 & 26.52 & 0.7867
& 28.67 & 28.08 & 0.7390
& 20.81 & 25.93 & 0.7642
& 32.57 & 26.28 & 0.7451 \\

& \textbf{\our{}}
& \cellcolor{green!15}25.68
& \cellcolor{green!15}26.89
& \cellcolor{green!15}0.7752
& \cellcolor{green!15}28.04
& \cellcolor{green!15}26.75
& \cellcolor{green!15}0.7861
& \cellcolor{green!15}27.72
& \cellcolor{green!15}28.11
& \cellcolor{green!15}0.7385
& \cellcolor{green!15}19.61
& \cellcolor{green!15}25.97
& \cellcolor{green!15}0.7617
& \cellcolor{green!15}31.29
& \cellcolor{green!15}26.45
& \cellcolor{green!15}0.7431 \\

\bottomrule
\end{tabular}%
}

\vspace{-3mm}
\end{table*}

\textbf{Datasets}
MultiGen-20M~\cite{multigen} and COCO~\cite{coco} serve as large-scale benchmarks. Models trained on MultiGen-20M are tested on the COCO 2017 validation set to measure cross-dataset generalization, and COCO-trained models are evaluated on their own validation split. Flickr8k~\cite{flicker8k}, CUB-200~\cite{CUB_200_2011} and Oxford Flowers~\cite{oxford-flower}, with captions from~\cite{flowers-cap}, test fine-grained generation of textures, visual details and caption alignment. We split each of these 3 datasets into 80\% training and 20\% validation images.

\textbf{Training Protocol:}
All experiments are conducted under a unified setup using the AdamW optimizer \cite{Adamw}, constant with warmup scheduling, and mixed-precision (\texttt{bf16}) training. We evaluate our approach on 3 models, SANA 0.6B and 1.6B~\cite{sana} and Stable Diffusion 3 Medium~\cite{esser2024sd3}. For comparison, we consider three recent baseline methods: SRA~\cite{sra}, Temporal Diff~\cite{temporaldiff}, and SpeeD~\cite{Speed}. All models are fine-tuned for $10$k steps on $512 \times 512$ images, with a batch size of $8$. Base denotes the same model fine-tuned under the same protocol with the standard absolute objective of Eq.~\eqref{eq:mean}. We select $\tau$ and $\lambda$ on a subset sampled from the training data, never on the evaluation splits.

\textbf{Evaluation Protocol:}
We evaluate generated images using Fr\'{e}chet Inception Distance (FID)~\cite{fid}, CLIP score~\cite{clipscore}, and Learned Perceptual Image Patch Similarity (LPIPS)~\cite{lpips}. FID measures distributional similarity to real images (quality and diversity). CLIP score captures alignment with text prompts, while LPIPS assesses perceptual similarity. FID is computed using the Inception-V3 network with 2048-dimensional pool features. CLIP Score is computed using the CLIP ViT-L/14 model from OpenAI. LPIPS is computed with a VGG backbone between each generated image and the ground-truth image of the same caption.
Additional settings are given in Appendix~\ref{sec:supp_setup}.

\begin{figure*}[t]
    \centering
    \includegraphics[
    width=1.\linewidth,
    trim=0.5cm 0.5cm 0.5cm 0.5cm,
    clip
    ]{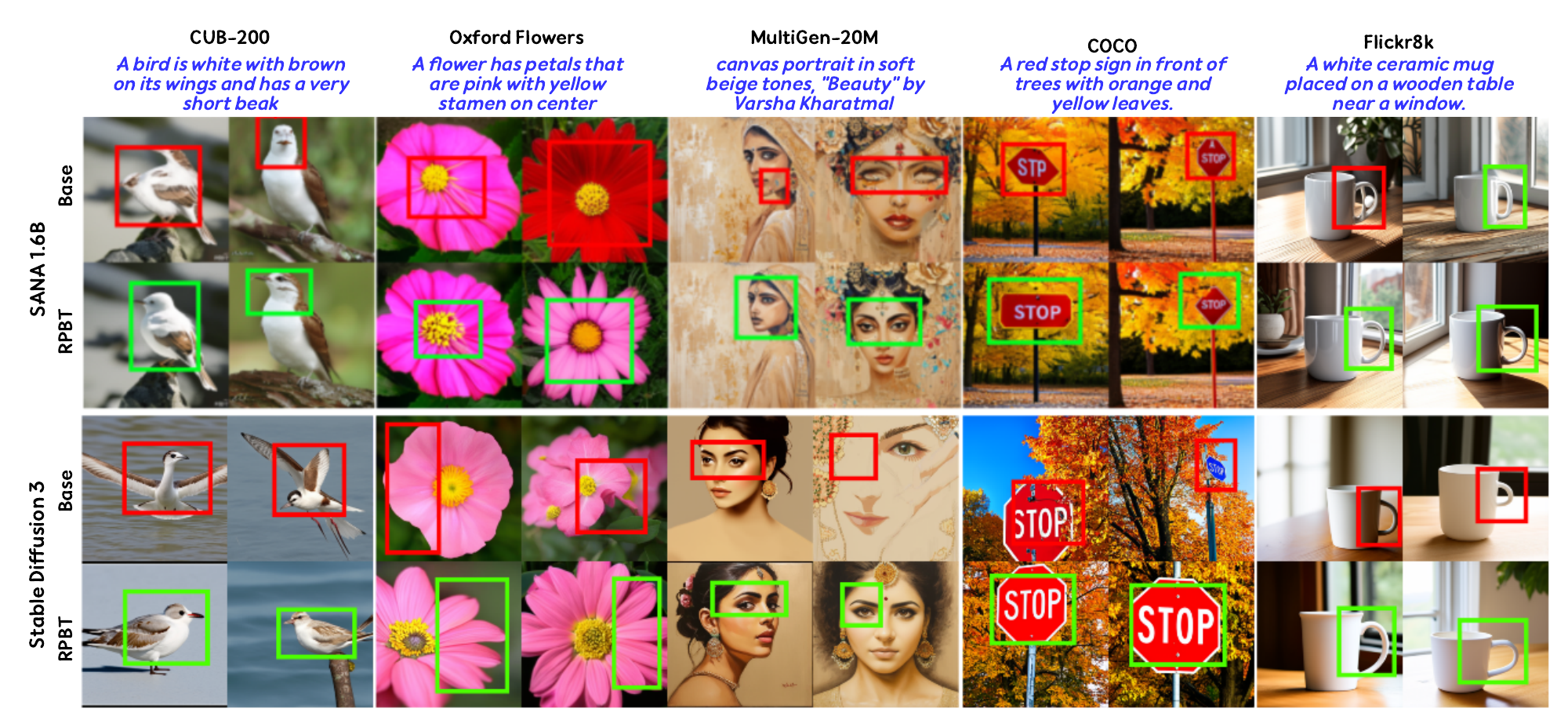}

    \vspace{-2mm}
    \caption{Visual comparison of generated samples.
        \textcolor{red}{\textbf{Red boxes}} mark missing details or artifacts of the Base model.
        \textcolor{green}{\textbf{Green boxes}} mark details that \our{} generates correctly.
        All comparisons use the same seed. The prompt is shown below each dataset name.}
    \label{fig:sameseed}
    \vspace{-6mm}
\end{figure*}

\newcommand{\tbd}{\textcolor{red}{\textbf{TBD}}}

\begin{table}[t]
\centering
\small
\caption{Component-wise ablation of \our{} on COCO with SANA 0.6B. Each row changes one component of the final setting, shown in the last row.}
\vspace{-2mm}
\label{tab:abla}
\resizebox{\linewidth}{!}{%
\begin{tabular}{l|lcc}
\toprule
\textbf{Component} & \textbf{Setting} & \textbf{FID}$\downarrow$ & \textbf{CLIP}$\uparrow$ \\
\midrule

\multirow{3}{*}{\textbf{Objective}}
& Absolute objective $\mathcal L_{\mathrm{abs}}$ only (Base) & 31.61 & 26.81 \\
& $\mathcal L_{\mathrm{abs}}$ with matched learning rate & 33.45 & 26.85 \\
& $\mathcal L_{\mathrm{abs}}$ with loss proportional reweighting & 33.60 & 26.82 \\
\midrule

\textbf{Pairing}
& One timestep for the whole batch & 33.25 & 26.87 \\
\midrule

\textbf{Normalization}
& Raw gap, without $s_k$ & 31.80 & 26.95 \\
\midrule

\multirow{2}{*}{\textbf{Comparison}}
& Bradley--Terry style, $\log(1+e^{\Delta_k})$ & 34.66 & 26.54 \\
& Reversed reference, gradient to lower loss & 39.64 & 25.53 \\
\midrule

\textbf{Reference}
& Without $\operatorname{sg}$ on $\ell_k^-$ and $s_k$ & 36.18 & 26.33 \\
\midrule

\multirow{4}{*}{\textbf{Temperature}}
& $\tau=0.01$ & 30.99 & 26.43 \\
& $\tau=0.05$ & 30.87 & 26.93 \\
& $\tau=0.5$ & 31.41 & 26.88 \\
& $\tau=5.0$ & 32.99 & 26.59 \\
\midrule

\multirow{3}{*}{\textbf{Mixing}}
& $\lambda=0.1$ & 31.90 & 26.90 \\
& $\lambda=1$, relative objective only & 34.20 & 26.50 \\
\midrule

\rowcolor{green!20}
\textbf{Ours} & \textbf{\our{}} ($\tau{=}0.1$, $\lambda{=}0.5$)
& \textbf{30.55} & \textbf{27.16} \\
\bottomrule
\end{tabular}%
}
\vspace{-5mm}
\end{table}
\vspace{-3mm}
\subsection{Results and Discussion}
\textbf{Quantitative Analysis:}
Table~\ref{tab:results_large} compares \our{} with SpeeD, Temporal Diff and SRA on 5 datasets at $512\times 512$ resolution, using SANA 1.6B, SANA 0.6B and Stable Diffusion 3. After 10k training steps, \our{} achieves the lowest FID and LPIPS and the highest CLIP score for every dataset and model. The proposed loss therefore improves visual quality while preserving alignment with the prompts across architectures and datasets.

\begin{figure*}[t]
    \centering
    \includegraphics[width=\linewidth, height=6.5cm]{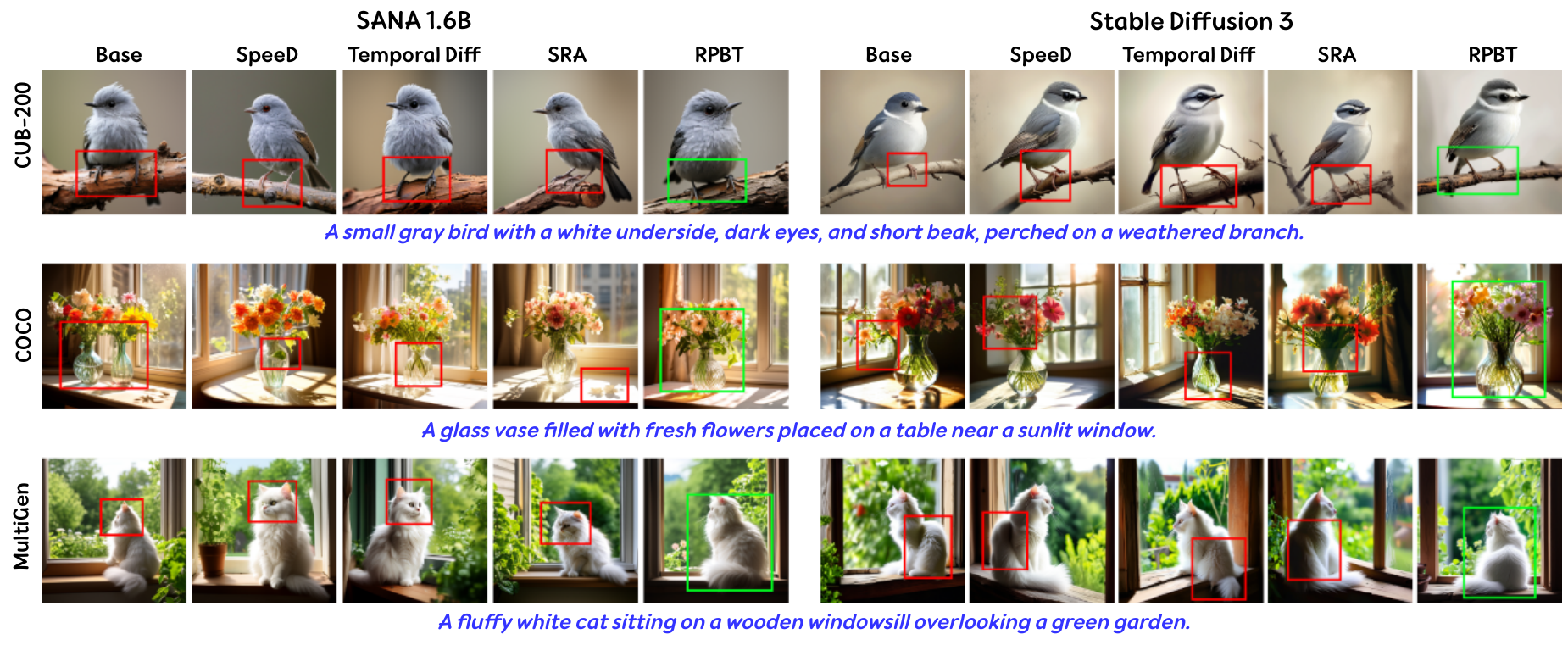}
    \vspace{-5mm}
        \caption{Visual comparison of generated samples. 
        \textcolor{red}{\textbf{Red boxes}} mark missing details or artifacts of the baselines.
        \textcolor{green}{\textbf{Green boxes}} mark details that \our{} generates correctly.
        All comparisons use the same seed. Prompts are shown in \textcolor{blue}{blue}.}
        \label{fig:baseline_comp}
    \vspace{-6mm}
\end{figure*}
\textbf{Qualitative Analysis.}
Figure~\ref{fig:sameseed} compares generated images on CUB-200, Oxford Flowers, MultiGen-20M, COCO and Flickr8k. Baseline models often lose fine visual and semantic details, which gives wrong bird and flower colors, unrealistic interactions with branches, distorted faces and inaccurate text. Figure~\ref{fig:baseline_comp} compares \our{} with Base, SpeeD, SRA and Temporal Diff on SANA 1.6B and Stable Diffusion 3. \our{} produces sharper images that better preserve object boundaries, textures, colors and the content of the caption (green boxes), while the other methods show artifacts or miss details (red boxes).

\noindent\textbf{Additional experiments.}
Appendix~\ref{sec:supp_results} reports results with 100k training steps, compares \our{} with noise level weighting and timestep sampling schemes on SANA 0.6B, reports community checkpoints and training budgets from 10k to 100k steps, and gives more visual comparisons.

\subsection{Ablation Study}
\label{sec:ablations}

We run ablations on COCO, whose scene and compositional diversity gives large within-batch variation in sample difficulty, which makes it a demanding test-bed for the pairwise mechanism. All experiments use SANA-0.6B trained for 10{,}000 steps under the main evaluation protocol. Table~\ref{tab:abla} changes one component of the final setting at a time, and the blocks follow the design of \S\ref{sec:method}. The ablations test the mechanisms analyzed in Propositions~\ref{prop:rpbt_allocation} and~\ref{prop:rpbt_routing}, which route the gradient to the harder member of each pair and attenuate widely separated pairs.

\noindent\textbf{Objective.}
The absolute objective with standard mean reduction (Eq.~\eqref{eq:mean}) is the Base model of Table~\ref{tab:results_large}, with an FID of 31.61 and a CLIP score of 26.81. To understand whether the improvement comes from the relative term or other optimization effects, we test two alternatives: matching the learning rate (FID 33.45, CLIP 26.85) and assigning higher weights to samples with larger losses (FID 33.60, CLIP 26.82). Neither improves FID over the baseline. In contrast, adding the relative term improves FID to 30.55 and CLIP to 27.16. This suggests that the improvement comes from comparing instances with one another, rather than from a different step size or a global reweighting by loss.

\noindent\textbf{Pairing.}
Our default draws a shared timestep within each pair and independent timesteps across pairs, so the batch keeps its natural spread of noise levels. Since each pair already shares its timestep, using one timestep for the whole batch only removes the spread of noise levels across pairs. Each update then trains a single noise level, which gives a less representative training signal. The result falls behind the mean-reduction baseline in FID (FID 33.25, CLIP 26.87), so the benefit is lost.

\noindent\textbf{Normalization.}
Dividing the gap by $s_k$ makes the comparison invariant to the overall loss scale. Using the raw gap instead degrades both metrics (FID 31.80, CLIP 26.95), since raw loss differences are not comparable across pairs of different magnitude.

\noindent\textbf{Comparison.}
We compare the logistic comparison against two alternatives. The Bradley--Terry style loss $\log(1+e^{\Delta_k})$ does not saturate. Its gradient grows as the gap widens, so it keeps pulling on widely separated pairs that the logistic comparison attenuates, and it is worse than the mean baseline in both metrics (FID 34.66, CLIP 26.54). Reversing the reference so the gradient goes to the lower loss does worse still (FID 39.64, CLIP 25.53), which confirms that the gain comes from focusing on the harder member of each pair. The logistic comparison is most sensitive when the two losses are close and saturates for large gaps, and it gives the best result.

\noindent\textbf{Reference.}
As discussed in \S\ref{sec:relative}, the stop-gradient on $\ell^{-}_k$ and $s_k$ makes the lower loss a fixed reference, so the relative loss can only shrink by lowering the higher loss. Without it, the model can reduce the gap by inflating $\ell^{-}_k$, which gives no useful learning signal and falls below the mean-reduction baseline (FID 36.18, CLIP 26.33).

\noindent\textbf{Temperature $\tau$.}
Since $\tau$ rescales the gap $\Delta_k$, it controls how many pairs saturate (\S\ref{sec:properties}). A small $\tau=0.01$ saturates nearly every pair and restricts the gradient to a narrow band of near-tied samples, which keeps a FID gain over the baseline but lowers CLIP (FID 30.99, CLIP 26.43). Raising $\tau$ to $0.05$ widens that band and recovers CLIP (FID 30.87, CLIP 26.93), and $\tau=0.5$ stays close (FID 31.41, CLIP 26.88), so all 3 settings improve FID over the baseline. A large $\tau=5.0$ sets $w_k$ close to one for every pair, so the harder member gets the full gradient regardless of the gap, and the result falls below the baseline (FID 32.99, CLIP 26.59). Our default $\tau=0.1$ gives the best result between these extremes.

\noindent\textbf{Mixing coefficient $\lambda$.}
The coefficient $\lambda$ balances the absolute anchor against the relative term. A small $\lambda=0.1$ gives a small CLIP gain but no FID gain over the baseline (FID 31.90, CLIP 26.90). The purely relative objective ($\lambda=1$) is worse than the mean-reduction baseline (FID 34.20, CLIP 26.50). Without the absolute term, the reference member of each pair receives no gradient and nothing ties the model to its regression target, consistent with the anchoring bound in Theorem~\ref{thm:rpbt_deviation}, which loosens as $\lambda\to1$. The balanced setting $\lambda=0.5$ gives the best result (FID 30.55, CLIP 27.16).

\section{Related Work}
\label{sec:related}

\noindent\textbf{Loss weighting and timestep sampling.}
P2~\cite{choi2022p2}, Min-SNR~\cite{hang2023minsnr} and the ELBO view of~\cite{kingma2023understanding} weight the loss by the signal to noise ratio, EDM~\cite{karras2022edm} and EDM2~\cite{karras2024edm2} normalize it across noise levels, and logit normal sampling~\cite{esser2024sd3} and SpeeD~\cite{Speed} change how timesteps are drawn. All of them treat instances at one timestep alike, and \our{} can be combined with any of them.

\noindent\textbf{Learning from hard examples.}
OHEM~\cite{shrivastava2016ohem}, focal loss~\cite{lin2017focal}, importance sampling~\cite{katharopoulos2018importance}, online batch selection~\cite{loshchilov2016online} and curriculum or self-paced learning~\cite{bengio2009curriculum,kumar2010selfpaced,das2026uncertainty} score each sample by its own loss or gradient. In diffusion~\cite{das2026efficienttextguidedconvolutionaladapter,das2026unityattentionflownetworks,das2025generative} this score also reflects the sampled noise level, so \our{} compares losses only within a timestep.

\noindent\textbf{Pairwise objectives.}
The Bradley--Terry model~\cite{bradley1952rank} and ranking losses such as RankNet~\cite{burges2005ranknet} learn from comparisons, as do preference reward models~\cite{christiano2017deep,das2026saldselfreferencedadvantagelearning,das2026fspo,das2026muonrt} and DPO~\cite{rafailov2023dpo}. Diffusion-DPO~\cite{wallace2024diffusiondpo} compares the denoising losses of a preferred and a rejected image for one prompt against a frozen reference model, using human labels. \our{} needs no labels or reference model, pairs different training instances at a shared timestep, and directs the gradient to the harder instance of each pair.

\vspace{-3mm}
\section{Conclusion}
In this work, we show that the absolute diffusion loss mixes the difficulty of a sample with that of its noise level. \our{} adds a relative loss between random pairs that share a timestep, takes the lower loss as a detached reference and directs the gradient to the harder member, while the absolute term keeps the model tied to its regression target. Our analysis shows that the relative term attenuates widely separated pairs and activates harder instances more often, and that the absolute term bounds how far the learned field can move. Across 3 models and 5 datasets, \our{} improves FID, CLIP score and LPIPS over mean reduction and recent training methods at $O(n)$ cost. Extending relative difficulty to pretraining is a promising direction.

\section*{LLM Usage Statement}
We used large language models only to refine the writing of this paper, such as grammar, wording and readability. They did not contribute to the research ideas, the method, the experiments or the analysis of the results. The authors take full responsibility for all content of this paper.

{
    \small
    \bibliographystyle{ieeenat_fullname}
    \bibliography{main,supp}

\begin{thebibliography}{50}
\providecommand{\natexlab}[1]{#1}
\providecommand{\url}[1]{\texttt{#1}}
\expandafter\ifx\csname urlstyle\endcsname\relax
  \providecommand{\doi}[1]{doi: #1}\else
  \providecommand{\doi}{doi: \begingroup \urlstyle{rm}\Url}\fi

\bibitem[Bengio et~al.(2009)Bengio, Louradour, Collobert, and Weston]{bengio2009curriculum}
Yoshua Bengio, J{\'e}r{\^o}me Louradour, Ronan Collobert, and Jason Weston.
\newblock Curriculum learning.
\newblock In \emph{Proceedings of the 26th International Conference on Machine Learning (ICML)}, pages 41--48, 2009.

\bibitem[Bradley and Terry(1952)]{bradley1952rank}
Ralph~Allan Bradley and Milton~E. Terry.
\newblock Rank analysis of incomplete block designs: {I}. {The} method of paired comparisons.
\newblock \emph{Biometrika}, 39\penalty0 (3/4):\penalty0 324--345, 1952.

\bibitem[Burges et~al.(2005)Burges, Shaked, Renshaw, Lazier, Deeds, Hamilton, and Hullender]{burges2005ranknet}
Chris Burges, Tal Shaked, Erin Renshaw, Ari Lazier, Matt Deeds, Nicole Hamilton, and Greg Hullender.
\newblock Learning to rank using gradient descent.
\newblock In \emph{Proceedings of the 22nd International Conference on Machine Learning (ICML)}, pages 89--96, 2005.

\bibitem[Choi et~al.(2022)Choi, Lee, Shin, Kim, Kim, and Yoon]{choi2022p2}
Jooyoung Choi, Jungbeom Lee, Chaehun Shin, Sungwon Kim, Hyunwoo Kim, and Sungroh Yoon.
\newblock Perception prioritized training of diffusion models.
\newblock In \emph{Proceedings of the IEEE/CVF Conference on Computer Vision and Pattern Recognition (CVPR)}, pages 11472--11481, 2022.

\bibitem[Christiano et~al.(2017)Christiano, Leike, Brown, Martic, Legg, and Amodei]{christiano2017deep}
Paul~F. Christiano, Jan Leike, Tom~B. Brown, Miljan Martic, Shane Legg, and Dario Amodei.
\newblock Deep reinforcement learning from human preferences.
\newblock In \emph{Advances in Neural Information Processing Systems (NeurIPS)}, 2017.

\bibitem[Das et~al.(2025)Das, Mahto, Wang, Jamali, Singh, and Roy]{das2025generative}
Aryan Das, Rajul Mahto, Wentao Wang, Ali Jamali, Pravendra Singh, and Swalpa~Kumar Roy.
\newblock A generative framework for detection and classification of plant leaf disease using diffusion network.
\newblock \emph{Applied Soft Computing}, 177:\penalty0 113152, 2025.

\bibitem[Das et~al.(2026{\natexlab{a}})Das, Bhattacharya, and Verma]{das2026fspo}
Aryan Das, Arnab Bhattacharya, and Vinay~Kumar Verma.
\newblock Function-space temporal self-distillation for policy optimization.
\newblock \emph{arXiv preprint arXiv:2610.19687}, 2026{\natexlab{a}}.

\bibitem[Das et~al.(2026{\natexlab{b}})Das, Biswas, Abdar, and Verma]{das2026unityattentionflownetworks}
Aryan Das, Koushik Biswas, Moloud Abdar, and Vinay~Kumar Verma.
\newblock {UNITY}: Attention flow networks for adaptive conditioning in diffusion.
\newblock \emph{arXiv preprint arXiv:2606.20971}, 2026{\natexlab{b}}.

\bibitem[Das et~al.(2026{\natexlab{c}})Das, Biswas, Roy, Patro, and Verma]{das2026efficienttextguidedconvolutionaladapter}
Aryan Das, Koushik Biswas, Swalpa~Kumar Roy, Badri~Narayana Patro, and Vinay~Kumar Verma.
\newblock Efficient text-guided convolutional adapter for the diffusion model.
\newblock In \emph{Proceedings of the IEEE/CVF Winter Conference on Applications of Computer Vision (WACV)}, 2026{\natexlab{c}}.

\bibitem[Das et~al.(2026{\natexlab{d}})Das, Dey, Biswas, Roy, Abdar, Bhattacharya, and Verma]{das2026saldselfreferencedadvantagelearning}
Aryan Das, Surjo Dey, Koushik Biswas, Swalpa~Kumar Roy, Moloud Abdar, Arnab Bhattacharya, and Vinay~Kumar Verma.
\newblock {SALD}: Self-referenced advantage learning for diffusion models.
\newblock \emph{arXiv preprint arXiv:2610.01496}, 2026{\natexlab{d}}.

\bibitem[Das et~al.(2026{\natexlab{e}})Das, Rachamalla, Biswas, Roy, and Verma]{das2026uncertainty}
Aryan Das, Tanishq Rachamalla, Koushik Biswas, Swalpa~Kumar Roy, and Vinay~Kumar Verma.
\newblock Uncertainty-aware vision-language segmentation for medical imaging.
\newblock In \emph{Proceedings of the IEEE/CVF Winter Conference on Applications of Computer Vision (WACV)}, pages 8490--8499, 2026{\natexlab{e}}.

\bibitem[Das et~al.(2026{\natexlab{f}})Das, Verma, and Mishra]{das2026muonrt}
Aryan Das, Vinay~Kumar Verma, and Aakansha Mishra.
\newblock {MUON-RT}: Reusing the teacher's trajectory for momentum-free {Muon} for {LLM} self-distillation.
\newblock \emph{arXiv preprint arXiv:2610.41104}, 2026{\natexlab{f}}.

\bibitem[Esser et~al.(2024)Esser, Kulal, Blattmann, Entezari, M{\"u}ller, Saini, Levi, Lorenz, Sauer, Boesel, Podell, Dockhorn, English, Lacey, Goodwin, Marek, and Rombach]{esser2024sd3}
Patrick Esser, Sumith Kulal, Andreas Blattmann, Rahim Entezari, Jonas M{\"u}ller, Harry Saini, Yam Levi, Dominik Lorenz, Axel Sauer, Frederic Boesel, Dustin Podell, Tim Dockhorn, Zion English, Kyle Lacey, Alex Goodwin, Yannik Marek, and Robin Rombach.
\newblock Scaling rectified flow transformers for high-resolution image synthesis.
\newblock In \emph{Proceedings of the 41st International Conference on Machine Learning (ICML)}, pages 12606--12633, 2024.

\bibitem[Hang et~al.(2023)Hang, Gu, Li, Bao, Chen, Hu, Geng, and Guo]{hang2023minsnr}
Tiankai Hang, Shuyang Gu, Chen Li, Jianmin Bao, Dong Chen, Han Hu, Xin Geng, and Baining Guo.
\newblock Efficient diffusion training via {Min-SNR} weighting strategy.
\newblock In \emph{Proceedings of the IEEE/CVF International Conference on Computer Vision (ICCV)}, pages 7441--7451, 2023.

\bibitem[Hessel et~al.(2021)Hessel, Holtzman, Forbes, Le~Bras, and Choi]{clipscore}
Jack Hessel, Ari Holtzman, Maxwell Forbes, Ronan Le~Bras, and Yejin Choi.
\newblock {CLIPScore}: A reference-free evaluation metric for image captioning.
\newblock In \emph{Proceedings of the 2021 Conference on Empirical Methods in Natural Language Processing (EMNLP)}, pages 7514--7528, 2021.

\bibitem[Heusel et~al.(2017)Heusel, Ramsauer, Unterthiner, Nessler, and Hochreiter]{fid}
Martin Heusel, Hubert Ramsauer, Thomas Unterthiner, Bernhard Nessler, and Sepp Hochreiter.
\newblock {GANs} trained by a two time-scale update rule converge to a local {Nash} equilibrium.
\newblock In \emph{Advances in Neural Information Processing Systems (NeurIPS)}, 2017.

\bibitem[Ho et~al.(2020)Ho, Jain, and Abbeel]{ho2020ddpm}
Jonathan Ho, Ajay Jain, and Pieter Abbeel.
\newblock Denoising diffusion probabilistic models.
\newblock In \emph{Advances in Neural Information Processing Systems (NeurIPS)}, pages 6840--6851, 2020.

\bibitem[Hodosh et~al.(2013)Hodosh, Young, and Hockenmaier]{flicker8k}
Micah Hodosh, Peter Young, and Julia Hockenmaier.
\newblock Framing image description as a ranking task: Data, models and evaluation metrics.
\newblock \emph{Journal of Artificial Intelligence Research}, 47:\penalty0 853--899, 2013.

\bibitem[Jiang et~al.(2026)Jiang, Wang, Li, Zhang, Wang, Wei, Dai, Zhang, and Wang]{sra}
Dengyang Jiang, Mengmeng Wang, Liuzhuozheng Li, Lei Zhang, Haoyu Wang, Wei Wei, Guang Dai, Yanning Zhang, and Jingdong Wang.
\newblock No other representation component is needed: Diffusion transformers can provide representation guidance by themselves.
\newblock In \emph{International Conference on Learning Representations (ICLR)}, 2026.

\bibitem[Karras et~al.(2022)Karras, Aittala, Aila, and Laine]{karras2022edm}
Tero Karras, Miika Aittala, Timo Aila, and Samuli Laine.
\newblock Elucidating the design space of diffusion-based generative models.
\newblock In \emph{Advances in Neural Information Processing Systems (NeurIPS)}, pages 26565--26577, 2022.

\bibitem[Karras et~al.(2024)Karras, Aittala, Lehtinen, Hellsten, Aila, and Laine]{karras2024edm2}
Tero Karras, Miika Aittala, Jaakko Lehtinen, Janne Hellsten, Timo Aila, and Samuli Laine.
\newblock Analyzing and improving the training dynamics of diffusion models.
\newblock In \emph{Proceedings of the IEEE/CVF Conference on Computer Vision and Pattern Recognition (CVPR)}, pages 24174--24184, 2024.

\bibitem[Katharopoulos and Fleuret(2018)]{katharopoulos2018importance}
Angelos Katharopoulos and Fran{\c{c}}ois Fleuret.
\newblock Not all samples are created equal: Deep learning with importance sampling.
\newblock In \emph{Proceedings of the 35th International Conference on Machine Learning (ICML)}, pages 2525--2534, 2018.

\bibitem[Kingma and Gao(2023)]{kingma2023understanding}
Diederik~P. Kingma and Ruiqi Gao.
\newblock Understanding diffusion objectives as the {ELBO} with simple data augmentation.
\newblock In \emph{Advances in Neural Information Processing Systems (NeurIPS)}, pages 65484--65516, 2023.

\bibitem[Kirstain et~al.(2023)Kirstain, Polyak, Singer, Matiana, Penna, and Levy]{pickscore}
Yuval Kirstain, Adam Polyak, Uriel Singer, Shahbuland Matiana, Joe Penna, and Omer Levy.
\newblock {Pick-a-Pic}: An open dataset of user preferences for text-to-image generation.
\newblock In \emph{Advances in Neural Information Processing Systems (NeurIPS)}, pages 36652--36663, 2023.

\bibitem[Kumar et~al.(2010)Kumar, Packer, and Koller]{kumar2010selfpaced}
M.~Pawan Kumar, Benjamin Packer, and Daphne Koller.
\newblock Self-paced learning for latent variable models.
\newblock In \emph{Advances in Neural Information Processing Systems (NeurIPS)}, pages 1189--1197, 2010.

\bibitem[Li and He(2025)]{li2025jit}
Tianhong Li and Kaiming He.
\newblock Back to basics: Let denoising generative models denoise.
\newblock \emph{arXiv preprint arXiv:2511.13720}, 2025.

\bibitem[Lin et~al.(2014)Lin, Maire, Belongie, Hays, Perona, Ramanan, Doll{\'a}r, and Zitnick]{coco}
Tsung-Yi Lin, Michael Maire, Serge Belongie, James Hays, Pietro Perona, Deva Ramanan, Piotr Doll{\'a}r, and C.~Lawrence Zitnick.
\newblock Microsoft {COCO}: Common objects in context.
\newblock In \emph{European Conference on Computer Vision (ECCV)}, pages 740--755, 2014.

\bibitem[Lin et~al.(2017)Lin, Goyal, Girshick, He, and Doll{\'a}r]{lin2017focal}
Tsung-Yi Lin, Priya Goyal, Ross Girshick, Kaiming He, and Piotr Doll{\'a}r.
\newblock Focal loss for dense object detection.
\newblock In \emph{Proceedings of the IEEE International Conference on Computer Vision (ICCV)}, pages 2980--2988, 2017.

\bibitem[Lipman et~al.(2023)Lipman, Chen, Ben-Hamu, Nickel, and Le]{lipman2023flow}
Yaron Lipman, Ricky T.~Q. Chen, Heli Ben-Hamu, Maximilian Nickel, and Matt Le.
\newblock Flow matching for generative modeling.
\newblock In \emph{International Conference on Learning Representations (ICLR)}, 2023.

\bibitem[Liu et~al.(2023)Liu, Gong, and Liu]{liu2023rectified}
Xingchao Liu, Chengyue Gong, and Qiang Liu.
\newblock Flow straight and fast: Learning to generate and transfer data with rectified flow.
\newblock In \emph{International Conference on Learning Representations (ICLR)}, 2023.

\bibitem[Loshchilov and Hutter(2015)]{loshchilov2016online}
Ilya Loshchilov and Frank Hutter.
\newblock Online batch selection for faster training of neural networks.
\newblock \emph{arXiv preprint arXiv:1511.06343}, 2015.

\bibitem[Loshchilov and Hutter(2019)]{Adamw}
Ilya Loshchilov and Frank Hutter.
\newblock Decoupled weight decay regularization.
\newblock In \emph{International Conference on Learning Representations (ICLR)}, 2019.

\bibitem[Nichol and Dhariwal(2021)]{nichol2021improved}
Alexander~Quinn Nichol and Prafulla Dhariwal.
\newblock Improved denoising diffusion probabilistic models.
\newblock In \emph{Proceedings of the 38th International Conference on Machine Learning (ICML)}, pages 8162--8171, 2021.

\bibitem[Nilsback and Zisserman(2008)]{oxford-flower}
Maria-Elena Nilsback and Andrew Zisserman.
\newblock Automated flower classification over a large number of classes.
\newblock In \emph{Sixth Indian Conference on Computer Vision, Graphics \& Image Processing (ICVGIP)}, pages 722--729, 2008.

\bibitem[Peebles and Xie(2023)]{peebles2023dit}
William Peebles and Saining Xie.
\newblock Scalable diffusion models with transformers.
\newblock In \emph{Proceedings of the IEEE/CVF International Conference on Computer Vision (ICCV)}, pages 4195--4205, 2023.

\bibitem[Qin et~al.(2023)Qin, Zhang, Yu, Feng, Yang, Zhou, Wang, Niebles, Xiong, Savarese, Ermon, Fu, and Xu]{multigen}
Can Qin, Shu Zhang, Ning Yu, Yihao Feng, Xinyi Yang, Yingbo Zhou, Huan Wang, Juan~Carlos Niebles, Caiming Xiong, Silvio Savarese, Stefano Ermon, Yun Fu, and Ran Xu.
\newblock {UniControl}: A unified diffusion model for controllable visual generation in the wild.
\newblock In \emph{Advances in Neural Information Processing Systems (NeurIPS)}, 2023.

\bibitem[Rafailov et~al.(2023)Rafailov, Sharma, Mitchell, Ermon, Manning, and Finn]{rafailov2023dpo}
Rafael Rafailov, Archit Sharma, Eric Mitchell, Stefano Ermon, Christopher~D. Manning, and Chelsea Finn.
\newblock Direct preference optimization: Your language model is secretly a reward model.
\newblock In \emph{Advances in Neural Information Processing Systems (NeurIPS)}, 2023.

\bibitem[Reed et~al.(2016)Reed, Akata, Lee, and Schiele]{flowers-cap}
Scott Reed, Zeynep Akata, Honglak Lee, and Bernt Schiele.
\newblock Learning deep representations of fine-grained visual descriptions.
\newblock In \emph{Proceedings of the IEEE Conference on Computer Vision and Pattern Recognition (CVPR)}, pages 49--58, 2016.

\bibitem[Rombach et~al.(2022)Rombach, Blattmann, Lorenz, Esser, and Ommer]{rombach2022ldm}
Robin Rombach, Andreas Blattmann, Dominik Lorenz, Patrick Esser, and Bj{\"o}rn Ommer.
\newblock High-resolution image synthesis with latent diffusion models.
\newblock In \emph{Proceedings of the IEEE/CVF Conference on Computer Vision and Pattern Recognition (CVPR)}, pages 10684--10695, 2022.

\bibitem[Sagawa et~al.(2020)Sagawa, Koh, Hashimoto, and Liang]{sagawa2020dro}
Shiori Sagawa, Pang~Wei Koh, Tatsunori~B. Hashimoto, and Percy Liang.
\newblock Distributionally robust neural networks for group shifts: On the importance of regularization for worst-case generalization.
\newblock In \emph{International Conference on Learning Representations (ICLR)}, 2020.
\newblock arXiv:1911.08731.

\bibitem[Salimans and Ho(2022)]{salimans2022progressive}
Tim Salimans and Jonathan Ho.
\newblock Progressive distillation for fast sampling of diffusion models.
\newblock In \emph{International Conference on Learning Representations (ICLR)}, 2022.

\bibitem[Schuhmann et~al.(2022)Schuhmann, Beaumont, Vencu, Gordon, Wightman, Cherti, Coombes, Katta, Mullis, Wortsman, Schramowski, Kundurthy, Crowson, Schmidt, Kaczmarczyk, and Jitsev]{aesthetc}
Christoph Schuhmann, Romain Beaumont, Richard Vencu, Cade Gordon, Ross Wightman, Mehdi Cherti, Theo Coombes, Aarush Katta, Clayton Mullis, Mitchell Wortsman, Patrick Schramowski, Srivatsa Kundurthy, Katherine Crowson, Ludwig Schmidt, Robert Kaczmarczyk, and Jenia Jitsev.
\newblock {LAION-5B}: An open large-scale dataset for training next generation image-text models.
\newblock In \emph{Advances in Neural Information Processing Systems (NeurIPS), Datasets and Benchmarks Track}, pages 25278--25294, 2022.

\bibitem[Shrivastava et~al.(2016)Shrivastava, Gupta, and Girshick]{shrivastava2016ohem}
Abhinav Shrivastava, Abhinav Gupta, and Ross Girshick.
\newblock Training region-based object detectors with online hard example mining.
\newblock In \emph{Proceedings of the IEEE Conference on Computer Vision and Pattern Recognition (CVPR)}, pages 761--769, 2016.

\bibitem[Song et~al.(2021)Song, Sohl-Dickstein, Kingma, Kumar, Ermon, and Poole]{song2021score}
Yang Song, Jascha Sohl-Dickstein, Diederik~P. Kingma, Abhishek Kumar, Stefano Ermon, and Ben Poole.
\newblock Score-based generative modeling through stochastic differential equations.
\newblock In \emph{International Conference on Learning Representations (ICLR)}, 2021.

\bibitem[Wah et~al.(2011)Wah, Branson, Welinder, Perona, and Belongie]{CUB_200_2011}
Catherine Wah, Steve Branson, Peter Welinder, Pietro Perona, and Serge Belongie.
\newblock The {Caltech-UCSD} {Birds-200-2011} dataset.
\newblock Technical Report CNS-TR-2011-001, California Institute of Technology, 2011.

\bibitem[Wallace et~al.(2024)Wallace, Dang, Rafailov, Zhou, Lou, Purushwalkam, Ermon, Xiong, Joty, and Naik]{wallace2024diffusiondpo}
Bram Wallace, Meihua Dang, Rafael Rafailov, Linqi Zhou, Aaron Lou, Senthil Purushwalkam, Stefano Ermon, Caiming Xiong, Shafiq Joty, and Nikhil Naik.
\newblock Diffusion model alignment using direct preference optimization.
\newblock In \emph{Proceedings of the IEEE/CVF Conference on Computer Vision and Pattern Recognition (CVPR)}, pages 8228--8238, 2024.

\bibitem[Wang et~al.(2025)Wang, Shi, Zhou, Li, Yuan, Shang, Peng, Zhang, and You]{Speed}
Kai Wang, Mingjia Shi, Yukun Zhou, Zekai Li, Zhihang Yuan, Yuzhang Shang, Xiaojiang Peng, Hanwang Zhang, and Yang You.
\newblock A closer look at time steps is worthy of triple speed-up for diffusion model training.
\newblock In \emph{Proceedings of the IEEE/CVF Conference on Computer Vision and Pattern Recognition (CVPR)}, pages 12934--12944, 2025.

\bibitem[Xie et~al.(2025)Xie, Chen, Chen, Cai, Tang, Lin, Zhang, Li, Zhu, Lu, and Han]{sana}
Enze Xie, Junsong Chen, Junyu Chen, Han Cai, Haotian Tang, Yujun Lin, Zhekai Zhang, Muyang Li, Ligeng Zhu, Yao Lu, and Song Han.
\newblock {SANA}: Efficient high-resolution image synthesis with linear diffusion transformers.
\newblock In \emph{International Conference on Learning Representations (ICLR)}, 2025.

\bibitem[Ying et~al.(2026)Ying, Pan, Prisacariu, and Wen]{temporaldiff}
Qizhen Ying, Yangchen Pan, Victor~Adrian Prisacariu, and Junfeng Wen.
\newblock Temporal difference learning for diffusion models.
\newblock In \emph{International Conference on Machine Learning (ICML)}, 2026.

\bibitem[Zhang et~al.(2018)Zhang, Isola, Efros, Shechtman, and Wang]{lpips}
Richard Zhang, Phillip Isola, Alexei~A. Efros, Eli Shechtman, and Oliver Wang.
\newblock The unreasonable effectiveness of deep features as a perceptual metric.
\newblock In \emph{Proceedings of the IEEE Conference on Computer Vision and Pattern Recognition (CVPR)}, pages 586--595, 2018.

\end{thebibliography}
}

\twocolumn[{\centering{\Large\bfseries Appendix\par}\vspace{1.5em}}]
\appendix
\setcounter{dbltopnumber}{4}
\renewcommand{\dbltopfraction}{0.9}
\renewcommand{\dblfloatpagefraction}{0.8}
\renewcommand{\textfraction}{0.07}

\section{Proofs of Theoretical Results}
\label{sec:rpbt_proofs}

This section proves the propositions and the theorem of \S\ref{sec:rpbt_theory}, with the notation of \S\ref{sec:method} and \S\ref{sec:rpbt_theory}. The batch size is $n=2m$, with one disjoint partner per instance, and paired losses are assumed distinct almost surely. The stop gradient operator $\operatorname{sg}[\cdot]$ prevents differentiation through the lower loss and the normalization scale in the relative loss.

\subsection{Proof of Proposition~\ref{prop:rpbt_allocation}}
\label{sec:prf_allocation}

\noindent\textbf{Gradient coefficients.}
For each pair $k$, define $s_k=\max\{\operatorname{sg}[(\ell_k^++\ell_k^-)/2],\delta\}$ and $\Delta_k=(\ell_k^+-\operatorname{sg}[\ell_k^-])/(\tau s_k)$ as in Eq.~\eqref{eq:rpbt_gap}, and let $r_k=s_k\varphi(\Delta_k)$ be the relative loss of Eq.~\eqref{eq:rpbt_pair_loss}. The assumption of distinct losses makes $\ell_k^+$ locally equal to one of the two differentiable absolute losses. Under the stop gradient convention,
\begin{equation}
    \nabla_\theta\Delta_k=\frac{\nabla_\theta\ell_k^+}{\tau s_k}.
    \label{eq:prf_gap_grad}
\end{equation}
Since $\varphi'(\Delta_k)=\varphi(\Delta_k)[1-\varphi(\Delta_k)]=w_k/4$, the relative objective contributes, for each pair,
\begin{equation}
\begin{aligned}
    \nabla_\theta\!\left[\frac{8\lambda\tau}{n}r_k\right]
    &=\frac{8\lambda\tau}{n}s_k\varphi'(\Delta_k)\nabla_\theta\Delta_k\\
    &=\frac{8\lambda}{n}\varphi'(\Delta_k)\nabla_\theta\ell_k^+
    =\frac{2\lambda}{n}w_k\nabla_\theta\ell_k^+.
\end{aligned}
\label{eq:prf_pair_grad}
\end{equation}
Adding the contribution of the absolute objective yields Eq.~\eqref{eq:grad}. Collecting coefficients gives
\begin{equation}
    \beta_k^+=\frac{1-\lambda+2\lambda w_k}{n},
    \qquad \beta_k^-=\frac{1-\lambda}{n},
    \label{eq:prf_coefficients}
\end{equation}
consistent with Eq.~\eqref{eq:rpbt_coefficients}.

\medskip
\noindent\textbf{Relative loss gap and pair sensitivity.}
Nonnegative losses give $\ell_k^+\ge\ell_k^-\ge0$. Since $s_k\ge(\ell_k^++\ell_k^-)/2$,
\begin{equation}
    0\le\Delta_k\le\frac{2}{\tau}.
    \label{eq:prf_gap_bound}
\end{equation}
For a positive sum of losses, this follows by dividing the nonnegative difference by their average. If both losses are zero, the numerator is zero and the same bound holds. The logistic identity
\begin{equation}
    w_k=4\varphi(\Delta_k)[1-\varphi(\Delta_k)]
    =\operatorname{sech}^{2}(\Delta_k/2)
    \label{eq:prf_weight_identity}
\end{equation}
and
\begin{equation}
    \frac{\mathrm d}{\mathrm dz}\operatorname{sech}^{2}(z/2)
    =-\operatorname{sech}^{2}(z/2)\tanh(z/2)<0
    \quad(z>0)
    \label{eq:prf_weight_derivative}
\end{equation}
show that the pair sensitivity is strictly decreasing for positive gaps, with
$\operatorname{sech}^{2}(1/\tau)\le w_k\le1$.

\medskip
\noindent\textbf{Scale and total coefficient bounds.}
For a common rescaling $\ell_k^\pm\mapsto\kappa\ell_k^\pm$ with $\kappa>0$, provided both the original and rescaled averages exceed $\delta$, one has $s_k\mapsto\kappa s_k$, and hence $\Delta_k$ and $w_k$ are unchanged.
By Eq.~\eqref{eq:prf_coefficients},
\begin{equation}
    \beta_k^+-\beta_k^-=\frac{2\lambda w_k}{n},
    \qquad
    \frac{1-\lambda}{n}\le\beta_k^-\le\beta_k^+
    \le\frac{1+\lambda}{n}.
    \label{eq:prf_coefficient_bounds}
\end{equation}
Summing over the $m=n/2$ pairs,
\begin{equation}
\begin{aligned}
    \sum_{i=1}^{n}\beta_i
    &=\sum_{k=1}^{m}(\beta_k^++\beta_k^-)\\
    &=1-\lambda+\frac{\lambda}{m}\sum_{k=1}^{m}w_k.
\end{aligned}
\label{eq:prf_total_weight}
\end{equation}
The bounds on $w_k$ give Eq.~\eqref{eq:thm_total_bound}, completing the proof.
\hfill$\square$

\subsection{Proof of Proposition~\ref{prop:rpbt_routing}}
\label{sec:prf_routing}

Under a uniformly random disjoint pairing, the partner of any fixed instance $i$ is uniform over the other $n-1$ instances. Let $P_{ik}=\Pr(L_i(T)>L_k(T))$, where $T\sim q$ is shared within the comparison and the noise draws are independent conditional on $T$. Then
\begin{equation}
    \Pr(i\text{ is active})
    =\frac{1}{n-1}\sum_{k\ne i}P_{ik}.
    \label{eq:prf_partner}
\end{equation}
For almost every $t$ under $q$, define $\bar F_{i,t}(y)=\Pr(L_i(t)>y\mid t)$. By the assumed first order stochastic dominance, $\bar F_{i,t}(y)\ge\bar F_{j,t}(y)$ for every $y$. For $k\notin\{i,j\}$, conditional independence gives
\begin{equation}
\begin{aligned}
    \Pr(L_i(t)>L_k(t)\mid t)
    &=\mathbb E[\bar F_{i,t}(L_k(t))\mid t]\\
    &\ge\mathbb E[\bar F_{j,t}(L_k(t))\mid t]\\
    &=\Pr(L_j(t)>L_k(t)\mid t).
\end{aligned}
\label{eq:prf_dominance}
\end{equation}
Integrating over $T$ yields $P_{ik}\ge P_{jk}$.

For the direct comparison between $i$ and $j$, the same argument implies
\begin{equation}
\begin{aligned}
    \Pr(L_i(t)>L_j(t)\mid t)
    &\ge\mathbb E[\bar F_{j,t}(L_j(t))\mid t]
    =\frac12,
\end{aligned}
\label{eq:prf_half}
\end{equation}
where the last equality follows from continuity of the conditional distribution of $L_j(t)$. By continuity and conditional independence, ties have probability zero, and therefore $P_{ji}=1-P_{ij}\le1/2$. Subtracting the probabilities that $i$ and $j$ are active,
\begin{equation}
\begin{aligned}
    &\Pr(i\text{ is active})-\Pr(j\text{ is active})\\
    &\;=\frac{1}{n-1}\Biggl[
        \sum_{k\notin\{i,j\}}(P_{ik}-P_{jk})
        +P_{ij}-P_{ji}\Biggr]\ge0.
\end{aligned}
\label{eq:prf_routing_difference}
\end{equation}
This proves Eq.~\eqref{eq:thm_routing}.
\hfill$\square$

\subsection{Proof of Theorem~\ref{thm:rpbt_deviation}}
\label{sec:prf_deviation}

\noindent\textbf{Step 1. Exchangeable training terms.}
Let $Z_i=(\mathbf x_{t_i}^{(i)},t_i,c_i)$ and $U_i=\mathbf u_{t_i}^{(i)}$. Write $\beta_i$ for the scalar coefficient multiplying $\nabla\ell_i$ in Eq.~\eqref{eq:grad}. Because the clean instances are i.i.d., pairing is uniform, timesteps are assigned independently across pairs from $q$, and noise realizations are independent, the tuples $(\beta_i,Z_i,U_i)$ are exchangeable across indices. Although the $Z_i$ are not independent within a pair, every $Z_i$ has the same marginal distribution $p$.

\medskip
\noindent\textbf{Step 2. Stationarity of the expected stop gradient update.}
Consider a bounded measurable perturbation $h$ of the prediction field. Applying the chain rule to $\mathcal L_{\mathrm{RPBT}}$ with only $s_k$ and $\ell_k^-$ detached gives Eq.~\eqref{eq:grad}. Its coefficients $\beta_i$ are evaluated at the current predictor $f$. For $f_\eta=f+\eta h$, the resulting first order directional update is
\begin{equation}
\begin{aligned}
    G_f(h)
    &=\mathbb E\!\left[\sum_{i=1}^{n}\beta_i\frac{2\omega(t_i)}{d}
      \bigl\langle f(Z_i)-U_i,h(Z_i)\bigr\rangle\right]\\
    &=\frac{2n}{d}\,
      \mathbb E\!\left[\omega(T)\beta
       \bigl\langle f(Z)-U,h(Z)\bigr\rangle\right],
\end{aligned}
\label{eq:prf_directional}
\end{equation}
where $(\beta,Z,U)$ has the distribution of a representative instance and $Z=(\mathbf x_T,T,C)$. At a stationary field $f^\star$, $G_{f^\star}(h)=0$ for all bounded measurable $h$. Since $\omega(T)>0$ almost surely, the standard characterization of conditional expectation gives
\begin{equation}
    \mathbb E\bigl[\beta\,(f^\star(Z)-U)\mid Z\bigr]=0
    \qquad\text{almost surely}.
    \label{eq:prf_pointwise}
\end{equation}
The assumed integrability of the expected first variations justifies conditioning and the exchange of differentiation with expectation.

\medskip
\noindent\textbf{Step 3. Weighted conditional mean.}
The coefficient bound in Proposition~\ref{prop:rpbt_allocation} implies $\beta\ge(1-\lambda)/n>0$ for $\lambda<1$. This lower bound is supplied by the absolute objective. Rearranging Eq.~\eqref{eq:prf_pointwise} yields
\begin{equation}
    f^\star(Z)
    =\frac{\mathbb E[\beta U\mid Z]}{\mathbb E[\beta\mid Z]},
    \label{eq:prf_weighted_mean}
\end{equation}
with the coefficients evaluated at $f^\star$. This identity characterizes stationarity of the stop gradient field, and it does not claim that $f^\star$ minimizes a fixed weighted least squares objective.

\medskip
\noindent\textbf{Step 4. Deviation from the flow matching field.}
Let $v(Z)=\mathbf v^{\mathrm{FM}}(Z)=\mathbb E[U\mid Z]$. Subtracting this conditional mean from Eq.~\eqref{eq:prf_weighted_mean}, and using $\mathbb E[U-v(Z)\mid Z]=0$, we get
\begin{equation}
    f^\star(Z)-v(Z)
    =\frac{\mathbb E[(\beta-1/n)(U-v(Z))\mid Z]}{\mathbb E[\beta\mid Z]}.
    \label{eq:prf_centered}
\end{equation}
Proposition~\ref{prop:rpbt_allocation} also gives
$|\beta-1/n|\le\lambda/n$ and
$\mathbb E[\beta\mid Z]\ge(1-\lambda)/n$. The conditional triangle inequality therefore implies
\begin{equation}
\begin{aligned}
    \|f^\star(Z)-v(Z)\|_2
    &\le\frac{(\lambda/n)
      \mathbb E[\|U-v(Z)\|_2\mid Z]}{(1-\lambda)/n}\\
    &=\frac{\lambda}{1-\lambda}
      \mathbb E[\|U-v(Z)\|_2\mid Z].
\end{aligned}
\label{eq:prf_deviation_bound}
\end{equation}
This is Eq.~\eqref{eq:thm_deviation}. If $\lambda=0$, the right-hand side vanishes. It also vanishes wherever $U$ is determined by $Z$, completing the proof.
\hfill$\square$

\begin{table}[t]
  \centering
  \small
  \caption{Training and evaluation configuration. LPIPS is computed against the ground-truth image of the same caption.}
  \label{tab:experimental_settings}
  \begin{tabular*}{\columnwidth}{@{\extracolsep{\fill}}ll@{}}
    \toprule
    \textbf{Parameters} & \textbf{Value} \\
    \midrule
    \multicolumn{2}{l}{\textit{\textbf{Model-specific settings}}} \\
    \addlinespace[2pt]
    SANA & \\
    \hspace{1em}Learning rate     & $1\times10^{-4}$ \\
    \hspace{1em}Inference steps   & 20 \\
    \hspace{1em}Guidance scale    & 5.0 \\
    \addlinespace[2pt]
    SD3 Medium & \\
    \hspace{1em}Learning rate     & $1\times10^{-4}$ \\
    \hspace{1em}Inference steps   & 28 \\
    \hspace{1em}Guidance scale    & 7.0 \\
    \addlinespace[2pt]
    PixArt-$\Sigma$ & \\
    \hspace{1em}Learning rate     & $2\times10^{-5}$ \\
    \hspace{1em}Inference steps   & 20 \\
    \hspace{1em}Guidance scale    & 5.0 \\
    
    \midrule
    \multicolumn{2}{l}{\textit{\textbf{Shared training settings}}} \\
    \addlinespace[2pt]
    Hardware                      & NVIDIA A6000 GPU \\
    Image resolution              & $512\times512$ \\
    Training steps                & 10{,}000 \\
    Batch size                    & 8 \\
    Mixed precision               & bfloat16 \\
    Optimizer                     & AdamW \\
    $(\beta_1,\beta_2)$           & $(0.9,\,0.999)$ \\
    Weight decay                  & $1\times10^{-2}$ \\
    $\epsilon$                    & $1\times10^{-8}$ \\
    LR scheduler                  & Constant with warmup \\
    Warmup steps                  & 500 \\
    \midrule
    \multicolumn{2}{l}{\textit{\textbf{Shared evaluation settings}}} \\
    \addlinespace[2pt]
    Evaluation batch size         & 32 \\
    Seeds                         & 0, 42, 100 \\
    FID                           & Inception-V3, 2048-d pool \\
    CLIP Score                    & CLIP ViT-L/14 \\
    LPIPS                         & VGG backbone \\
    \bottomrule
  \end{tabular*}
\end{table}

\providecommand{\tbd}{\textcolor{red}{\textbf{TODO}}}
\begin{table*}[t]
\centering
\caption{Comparison of Base and \our{} on SANA 1.6B and SANA 0.6B, on Oxford Flowers and COCO, at different numbers of training steps. The better value of each pair is in bold.}
\label{tab:combined_results}
\small

\resizebox{0.85\textwidth}{!}{%
\begin{tabular}{c l c c |ccc |ccc}
\toprule
& & & &
\multicolumn{3}{c}{\textbf{Oxford Flowers}} &
\multicolumn{3}{c}{\textbf{COCO}} \\
\cmidrule(lr){5-7}
\cmidrule(lr){8-10}

\textbf{Training Steps} &
\textbf{Model} &
\textbf{Variant} &
\textbf{Params (B)} &
\textbf{FID}$\downarrow$ &
\textbf{CLIP}$\uparrow$ &
\textbf{LPIPS}$\downarrow$ &
\textbf{FID}$\downarrow$ &
\textbf{CLIP}$\uparrow$ &
\textbf{LPIPS}$\downarrow$ \\
\midrule

\multirow{4}{*}{\textbf{10k}}
 & \textbf{SANA} & Base & 1.6 & 33.10 & 26.35 & 0.7896 & 26.51 & 26.43 & 0.7414 \\
 & \textbf{SANA} & \our{} & 1.6 & \textbf{30.97} & \textbf{26.67} & \textbf{0.7732} & \textbf{24.59} & \textbf{26.93} & \textbf{0.7396} \\
\addlinespace[1ex]
 & \textbf{SANA} & Base & 0.6 & 30.63 & 26.41 & 0.7806 & 31.61 & 26.81 & 0.7407 \\
 & \textbf{SANA} & \our{} & 0.6 & \textbf{27.04} & \textbf{26.89} & \textbf{0.7601} & \textbf{30.55} & \textbf{27.16} & \textbf{0.7393} \\
\midrule

\multirow{4}{*}{\textbf{20k}}
 & \textbf{SANA} & Base & 1.6 & 32.45 & 26.29 & 0.7841 & 26.31 & 26.53 & 0.7410 \\
 & \textbf{SANA} & \our{} & 1.6 & \textbf{30.52} & \textbf{26.72} & \textbf{0.7729} & \textbf{24.53} & \textbf{26.98} & \textbf{0.7388} \\
\addlinespace[1ex]
 & \textbf{SANA} & Base & 0.6 & 30.41 & 26.38 & 0.7761 & 31.55 & 26.93 & 0.7402 \\
 & \textbf{SANA} & \our{} & 0.6 & \textbf{26.83} & \textbf{26.91} & \textbf{0.7559} & \textbf{31.00} & \textbf{27.19} & \textbf{0.7385} \\
\midrule

\multirow{4}{*}{\textbf{30k}}
 & \textbf{SANA} & Base & 1.6 & 31.82 & 26.26 & 0.7790 & 26.24 & 26.89 & 0.7395 \\
 & \textbf{SANA} & \our{} & 1.6 & \textbf{30.06} & \textbf{26.78} & \textbf{0.7726} & \textbf{24.45} & \textbf{27.07} & \textbf{0.7370} \\
\addlinespace[1ex]
 & \textbf{SANA} & Base & 0.6 & 30.19 & 26.32 & 0.7719 & 31.48 & 26.88 & 0.7398 \\
 & \textbf{SANA} & \our{} & 0.6 & \textbf{26.56} & \textbf{26.98} & \textbf{0.7585} & \textbf{29.93} & \textbf{27.28} & \textbf{0.7375} \\
\midrule

\multirow{4}{*}{\textbf{50k}}
 & \textbf{SANA} & Base & 1.6 & 30.75 & 26.12 & 0.7698 & 26.19 & 26.94 & 0.7385 \\
 & \textbf{SANA} & \our{} & 1.6 & \textbf{29.37} & \textbf{26.98} & \textbf{0.7623} & \textbf{24.30} & \textbf{27.15} & \textbf{0.7355} \\
\addlinespace[1ex]
 & \textbf{SANA} & Base & 0.6 & 29.79 & 26.20 & 0.7643 & 31.42 & 26.90 & 0.7394 \\
 & \textbf{SANA} & \our{} & 0.6 & \textbf{25.97} & \textbf{27.29} & \textbf{0.7462} & \textbf{29.50} & \textbf{27.36} & \textbf{0.7365} \\
\midrule

\multirow{4}{*}{\textbf{100k}}
 & \textbf{SANA} & Base & 1.6 & 28.60 & 25.83 & 0.7378 & 26.15 & 26.99 & 0.7380 \\
 & \textbf{SANA} & \our{} & 1.6 & \textbf{26.87} & \textbf{27.48} & \textbf{0.7320} & \textbf{24.05} & \textbf{27.21} & \textbf{0.7345} \\
\addlinespace[1ex]
 & \textbf{SANA} & Base & 0.6 & 28.71 & 25.84 & 0.7373 & 31.37 & 26.92 & 0.7391 \\
 & \textbf{SANA} & \our{} & 0.6 & \textbf{25.05} & \textbf{27.73} & \textbf{0.7289} & \textbf{29.10} & \textbf{27.43} & \textbf{0.7357} \\

\bottomrule
\end{tabular}%
}
\end{table*}

\begin{table}[t]
\caption{
Scores of the publicly released pretrained checkpoints without fine-tuning, at $512\times512$ resolution.
}
\label{tab:result_community_only}
\centering
\small
\resizebox{\linewidth}{!}{%
\begin{tabular}{c lc|ccc}
\toprule
\textbf{Dataset} & \textbf{Model} & \textbf{Params (B)}
& \textbf{FID}$\downarrow$ & \textbf{CLIP}$\uparrow$ & \textbf{LPIPS}$\downarrow$ \\
\midrule
\multirow{4}{*}{\rotatebox{0}{\textbf{CUB-200}}}
& SANA & 1.6 & 23.94 & 25.38 & 0.7980 \\
& SANA & 0.6 & 27.35 & 25.01 & 0.8083 \\
& SD3 Medium & 2.0 & 24.49 & 24.45 & 0.7836\\
& PixArt-$\Sigma$ & 0.6 & 24.12 & 24.25 & 0.7686 \\
\midrule
\multirow{4}{*}{\rotatebox{0}{\textbf{COCO}}}
& SANA & 1.6 & 36.68 & 26.13 & 0.7615 \\
& SANA & 0.6 & 35.50 & 26.44 & 0.7649 \\
& SD3 Medium & 2.0 & 37.02 & 26.00 & 0.7973 \\
& PixArt-$\Sigma$ & 0.6 & 36.40 & 26.54 & 0.7782 \\
\midrule
\multirow{4}{*}{\rotatebox{0}{\textbf{MultiGen-20M}}}
& SANA & 1.6 & 28.66 & 25.73 & 0.7676 \\
& SANA & 0.6 & 34.05 & 25.38 & 0.7579 \\
& SD3 Medium & 2.0 & 29.61 & 25.25 & 0.7946 \\
& PixArt-$\Sigma$ & 0.6 & 27.92 & 25.39 & 0.7482 \\
\bottomrule
\end{tabular}%
}
\vspace{-2mm}
\end{table}

\begin{table*}[t]
\centering
\scriptsize
\caption{Results on PixArt-$\Sigma$, a diffusion model trained with the DDPM objective, on 5 datasets. Best values per metric are in bold.}
\label{tab:pixart_sigma}
\vspace{-1mm}

\setlength{\tabcolsep}{3.2pt}
\renewcommand{\arraystretch}{1.15}

\resizebox{\textwidth}{!}{%
\begin{tabular}{l*{15}{c}}
\toprule

\multirow{2}{*}{\textbf{Method}}
& \multicolumn{3}{c}{\textbf{COCO (2017)}}
& \multicolumn{3}{c}{\textbf{MultiGen-20M}}
& \multicolumn{3}{c}{\textbf{Flickr8k}}
& \multicolumn{3}{c}{\textbf{CUB-200}}
& \multicolumn{3}{c}{\textbf{Oxford Flowers}} \\

\cmidrule(lr){2-4}
\cmidrule(lr){5-7}
\cmidrule(lr){8-10}
\cmidrule(lr){11-13}
\cmidrule(lr){14-16}

& \textbf{FID}$\downarrow$
& \textbf{CLIP}$\uparrow$
& \textbf{LPIPS}$\downarrow$
& \textbf{FID}$\downarrow$
& \textbf{CLIP}$\uparrow$
& \textbf{LPIPS}$\downarrow$
& \textbf{FID}$\downarrow$
& \textbf{CLIP}$\uparrow$
& \textbf{LPIPS}$\downarrow$
& \textbf{FID}$\downarrow$
& \textbf{CLIP}$\uparrow$
& \textbf{LPIPS}$\downarrow$
& \textbf{FID}$\downarrow$
& \textbf{CLIP}$\uparrow$
& \textbf{LPIPS}$\downarrow$ \\

\midrule

Base
& 29.25 & 25.85 & 0.7652
& 31.63 & 25.82 & 0.7304
& 30.85 & 28.45 & 0.7176
& 22.23 & 25.46 & 0.7492
& 37.89 & 25.40 & 0.7688 \\

SpeeD
& 29.26 & 25.78 & 0.7532
& 31.41 & 25.84 & 0.7291
& 30.75 & 28.46 & 0.7154
& 22.16 & 25.41 & 0.7462
& 37.18 & 25.42 & 0.7699 \\

Temporal Diff
& 29.22 & 25.84 & 0.7593
& 31.30 & 25.43 & 0.7307
& 30.69 & 28.37 & 0.7172
& 22.15 & 25.41 & 0.7450
& 37.51 & 25.42 & 0.7682 \\

SRA
& 29.22 & 25.86 & 0.7575
& 31.30 & 25.89 & 0.7299
& 30.73 & 28.43 & 0.7157
& 22.14 & 25.00 & 0.7565
& 37.68 & 25.39 & 0.7707 \\

\midrule

\textbf{\our{}}
& \textbf{28.27}
& \textbf{25.93}
& \textbf{0.7520}
& \textbf{29.87}
& \textbf{26.07}
& \textbf{0.7285}
& \textbf{29.22}
& \textbf{28.52}
& \textbf{0.7147}
& \textbf{20.82}
& \textbf{25.57}
& \textbf{0.7445}
& \textbf{35.25}
& \textbf{25.48}
& \textbf{0.7674} \\

\bottomrule
\end{tabular}%
}

\vspace{-2mm}
\end{table*}

\begin{table}[t]
\centering
\small
\caption{Comparison with loss weighting methods on COCO with SANA 0.6B. Best values are in bold and second best are underlined.}
\label{tab:supp_weighting}
\begin{tabular*}{\columnwidth}{@{\extracolsep{\fill}}lccc@{}}
\toprule
\textbf{Method} & \textbf{FID}$\downarrow$ & \textbf{CLIP}$\uparrow$ & \textbf{LPIPS}$\downarrow$ \\
\midrule
Base & 31.61 & 26.81 & 0.7407 \\
\midrule
Min-SNR~\cite{hang2023minsnr} & 31.50 & 26.86 & \underline{0.7396} \\
DRO~\cite{sagawa2020dro} & 31.82 & 26.80 & 0.7400 \\
\midrule
SpeeD~\cite{Speed} & 31.46 & \underline{27.05} & 0.7410 \\
Temporal Diff~\cite{temporaldiff} & \underline{31.27} & 27.03 & 0.7425 \\
\midrule
\textbf{\our{}} & \textbf{30.55} & \textbf{27.16} & \textbf{0.7393} \\
\bottomrule
\end{tabular*}
\end{table}

\section{Adapting \our{} to Noise Prediction}
\label{sec:supp_noise_pred}

\S\ref{sec:method} writes \our{} for velocity prediction, but the method uses only the scalar loss of each instance, so it carries over to models that predict the noise, such as DDPM and PixArt-$\Sigma$. Such a model forms the noisy input $\mathbf x_t=\alpha_t\mathbf x_0+\sigma_t\boldsymbol\epsilon$ from a noise schedule $(\alpha_t,\sigma_t)$ and trains $\boldsymbol\epsilon_\theta(\mathbf x_t,t,c)$ to predict $\boldsymbol\epsilon$. The absolute loss of instance $i$ in Eq.~\eqref{eq:persample} becomes
\begin{equation}
    \ell_i(\theta)
    =\frac{\omega(t_i)}{d}\bigl\|
    \boldsymbol\epsilon_\theta(\mathbf x_{t_i}^{(i)},t_i,c_i)
    -\boldsymbol\epsilon^{(i)}\bigr\|_2^2 .
    \label{eq:supp_eps_loss}
\end{equation}
All other steps of Algorithm~\ref{alg:rpbt_training} stay the same. The 2 members of a pair share the timestep $t_k$ and receive independent noise, the relative loss gap and the relative loss follow Eqs.~\eqref{eq:rpbt_gap} and~\eqref{eq:rpbt_pair_loss}, and $\lambda$ mixes the absolute and relative objectives. Only the line that computes the target changes, from $\mathbf u_t=\boldsymbol\epsilon-\mathbf x_0$ to $\boldsymbol\epsilon$.

\noindent\textbf{Why does the comparison stay valid?}
The scale of the noise prediction loss changes strongly with the noise level, so a direct comparison of losses at different timesteps would again mix the difficulty of an instance with the sampled noise level. Because both members of a pair share $t_k$, the comparison is made at one noise level, and the normalization by the pair average $s_k$ removes the remaining difference in loss scale between pairs. A timestep weight $\omega(t)>0$, for example the Min-SNR weight, multiplies both losses of a pair by the same factor and cancels from $\Delta_k$ while the floor $\delta$ is inactive.

\noindent\textbf{Does the theory still hold?}
Propositions~\ref{prop:rpbt_allocation} and~\ref{prop:rpbt_routing} involve only the scalar losses and hold without change. The proof of Theorem~\ref{thm:rpbt_deviation} in \S\ref{sec:prf_deviation} uses only that $\ell_i$ is a weighted squared error to a target $U$. Setting $U=\boldsymbol\epsilon$ gives the same bound with the flow matching field replaced by the minimum mean squared error noise predictor $\boldsymbol\epsilon^\star(\mathbf x,t,c)=\mathbb E[\boldsymbol\epsilon\mid\mathbf x_t=\mathbf x,t,c]$,
\begin{equation}
    \bigl\|f^\star-\boldsymbol\epsilon^\star\bigr\|_2
    \le\frac{\lambda}{1-\lambda}\,
    \mathbb E\bigl[\|\boldsymbol\epsilon-\boldsymbol\epsilon^\star\|_2\mid\mathbf x_t=\mathbf x,t,c\bigr].
    \label{eq:supp_eps_bound}
\end{equation}
The same argument applies to any target trained with a weighted squared error, such as the clean image $\mathbf x_0$.

\noindent\textbf{Results.}
PixArt-$\Sigma$ predicts the noise, and Table~\ref{tab:pixart_sigma} trains it with \our{} under the loss of Eq.~\eqref{eq:supp_eps_loss}. \our{} improves over Base on all 5 datasets and all 3 metrics, which shows that the gains are not specific to flow matching.

\section{Detailed Experimental Procedure}
\label{sec:supp_setup}

All methods share one training and evaluation setup, so the comparison between Base and \our{} differs only in the training objective. Training uses AdamW with a constant learning rate after warmup, weight decay and mixed precision. The scores in Tables~\ref{tab:results_large} and~\ref{tab:abla} are the mean over 3 seeds (0, 42 and 100). At evaluation, all models of one backbone use the same inference steps and guidance scale. We report Fr\'{e}chet Inception Distance (FID) for image quality and diversity, CLIP score for alignment between text and image, and LPIPS for perceptual similarity to the ground-truth image of the same caption. Table~\ref{tab:experimental_settings} lists the full configuration.

\section{Additional Results}
\label{sec:supp_results}

This section adds evidence on how \our{} behaves during and after training. All methods fine-tune the same pretrained checkpoint with the same data and step budget, so the difference between \our{} and Base comes from the training objective alone.

\noindent\textbf{Pretrained checkpoints.} Table~\ref{tab:result_community_only} reports the publicly released pretrained checkpoints without fine-tuning, on 3 datasets (CUB-200, COCO and MultiGen-20M) and 4 backbones. For SANA 1.6B, SANA 0.6B and Stable Diffusion 3 Medium, the pretrained checkpoint is worse on every metric and dataset than both Base and \our{} after fine-tuning (Table~\ref{tab:results_large}). Base and \our{} start from the same checkpoint and both improve on it, and \our{} improves by a larger margin. For PixArt-$\Sigma$, fine-tuning improves every metric on CUB-200, while the pretrained checkpoint keeps a higher CLIP score on COCO and a lower FID on MultiGen-20M than both fine-tuned models (Table~\ref{tab:pixart_sigma}). This indicates that the gains of \our{} do not come from a weak starting point.

\noindent\textbf{Diffusion models trained with the DDPM objective.} The main experiments use flow matching models (SANA and Stable Diffusion 3 Medium). To test whether \our{} also applies to the DDPM objective, we train PixArt-$\Sigma$, a diffusion Transformer that predicts the noise, with \our{} as described in \S\ref{sec:supp_noise_pred}, keeping its training configuration. Table~\ref{tab:pixart_sigma} shows that \our{} improves over Base on all 5 datasets and all 3 metrics, and is best among all methods on every metric. Since \our{} operates only on the scalar loss of each instance, it applies to the DDPM objective without change.

\providecommand{\tbd}{\textcolor{red}{\textbf{TODO}}}

\begin{figure*}[p]
    \centering
    \includegraphics[height=0.96\textheight]{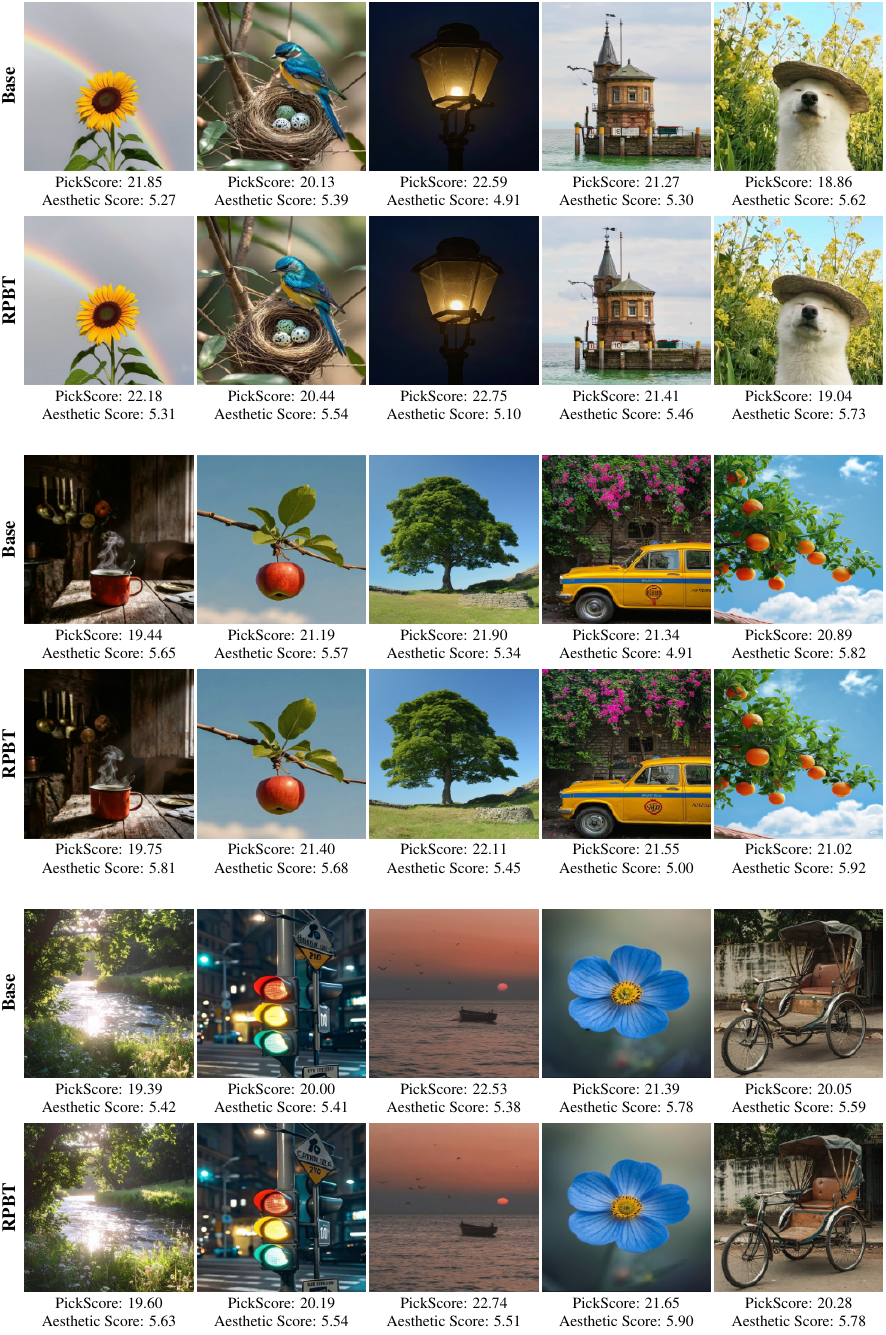}
    \caption{Images generated by Base and \our{} on SANA 1.6B with the same seed for each prompt, with the PickScore and Aesthetic Score of each image.}
    \label{fig:sup1}
\end{figure*}

\begin{figure*}[p]
    \centering
    \includegraphics[height=0.96\textheight]{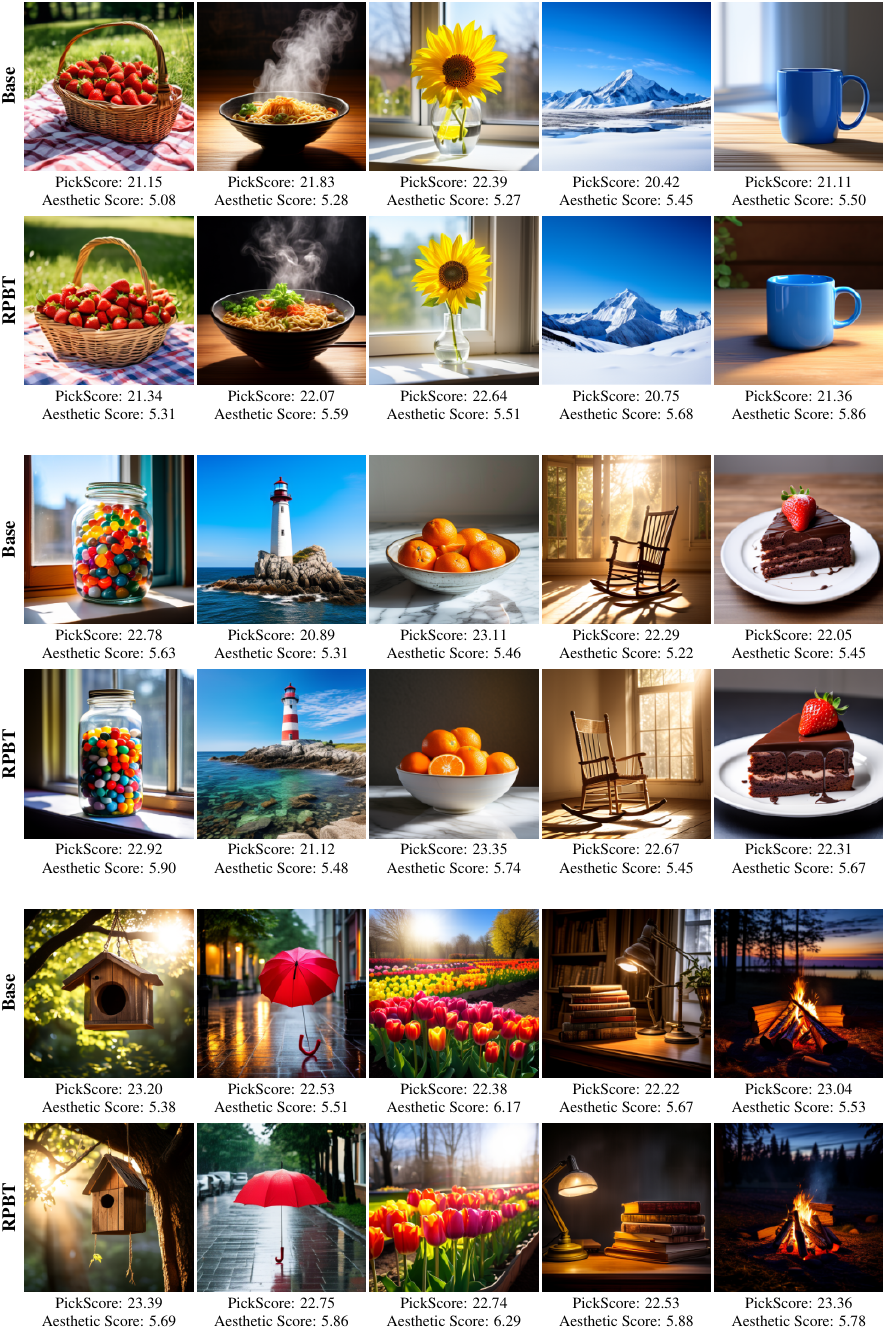}
    \caption{Images generated by Base and \our{} on SANA 1.6B with random seeds. \our{} has a higher PickScore and Aesthetic Score on all 15 prompts.}
    \label{fig:sup2}
\end{figure*}

\noindent\textbf{Qualitative results.} Figures~\ref{fig:sup1} and~\ref{fig:sup2} compare images on SANA 1.6B. Figure~\ref{fig:sup1} uses the same seed for both models of a prompt, so differences come only from the training objective, and Figure~\ref{fig:sup2} uses random seeds. Both figures show the PickScore~\cite{pickscore} and Aesthetic Score~\cite{aesthetc} of each image. \our{} has a higher value of both scores on all 30 prompts, and its images are sharper and follow the prompt more closely.

\subsection{What Happens If We Train 10$\times$ More?}
\label{sec:supp_longer}

The main results fine-tune every model for 10k steps. A gain at a short budget could mean that \our{} only speeds up early training while Base catches up later, or that the relative loss eventually hurts the model. Table~\ref{tab:combined_results} tests both cases by training SANA 1.6B and SANA 0.6B for 20k, 30k, 50k and 100k steps on Oxford Flowers and COCO.

\noindent\textbf{Does Base catch up?}
No. \our{} has a lower FID, a higher CLIP score and a lower LPIPS than Base in all 20 settings. The FID gap does not close with training. At 100k steps it is 1.73 and 2.10 for SANA 1.6B and 3.66 and 2.27 for SANA 0.6B, on Oxford Flowers and COCO respectively, and for SANA 0.6B on COCO it grows from 0.55 at 20k steps to 2.27 at 100k steps. In 3 of the 4 settings of model and dataset, \our{} at 10k steps already has a lower FID than Base at 100k steps, for example 24.59 against 26.15 for SANA 1.6B on COCO.

\noindent\textbf{Does \our{} degrade with longer training?}
No. The FID of \our{} at 100k steps is lower than at 10k steps in all 4 settings, from 30.97 to 26.87 and from 24.59 to 24.05 for SANA 1.6B, and from 27.04 to 25.05 and from 30.55 to 29.10 for SANA 0.6B, on Oxford Flowers and COCO respectively. It decreases at every step count except once, for SANA 0.6B on COCO between 10k and 20k steps (30.55 to 31.00). The relative loss therefore does not overfit the hard instances or destabilize training at 10$\times$ the main budget. This indicates that the gains at 10k steps do not come from training Base too briefly, and that \our{} keeps its advantage when the budget grows.

\providecommand{\tbd}{\textcolor{red}{\textbf{TODO}}}

\section{Comparison with Loss Weighting Methods}
\label{sec:supp_weighting}

\noindent\textbf{Is uniform training optimal?}
The standard objective averages the absolute losses of a minibatch, so every instance receives the same coefficient $1/n$ (Eq.~\eqref{eq:mean}). This is optimal only if every instance carries the same useful signal. At a fixed noise level, however, instances differ in difficulty, for example in the number of objects or in fine detail, and the uniform average lets the many easier instances dominate the gradient. Existing non-uniform methods change the weights along other axes. Timestep weighting and sampling, such as Min-SNR~\cite{hang2023minsnr} and SpeeD~\cite{Speed}, give the same weight to all instances at one noise level, so they cannot separate easy from hard instances. Loss based reweighting, such as DRO~\cite{sagawa2020dro}, raises the weight of the instances or groups with the largest loss, but in diffusion the size of a loss depends strongly on the sampled noise level, so these weights largely follow the timestep rather than the difficulty of the instance. \our{} makes the coefficients non-uniform only where the comparison is meaningful, between 2 instances at the same timestep, and normalizes their gap so that it does not depend on the loss scale. Its coefficients stay between $(1-\lambda)/n$ and $(1+\lambda)/n$ (Proposition~\ref{prop:rpbt_allocation}), so no instance is ignored, and the absolute objective keeps every stationary solution close to the flow matching field (Theorem~\ref{thm:rpbt_deviation}).

\noindent\textbf{Comparison.}
Table~\ref{tab:supp_weighting} compares Min-SNR and DRO with Base, \our{} and the 2 strongest baselines of Table~\ref{tab:results_large}, SpeeD and Temporal Diff~\cite{temporaldiff}, on SANA 0.6B trained on COCO for 10k steps under the main protocol. The rows of Base, SpeeD, Temporal Diff and \our{} are those of Table~\ref{tab:results_large}. Both loss weighting methods change FID by at most 0.21 from Base, with Min-SNR 0.11 lower and DRO 0.21 higher. SpeeD and Temporal Diff reach a lower FID and a higher CLIP score than both loss weighting methods, which is why Table~\ref{tab:results_large} compares against them, although Min-SNR has a lower LPIPS. \our{} gives the best value on all 3 metrics and lowers FID by 1.06 from Base and by 0.72 from Temporal Diff, the strongest baseline.

\section{Limitations}
\label{sec:supp_limitations}

\our{} compares instances only within a minibatch, so each instance meets 1 random partner per step, and the relative signal of a pair depends on which instances happen to share a batch. Larger batches or pairing by content, for example by caption similarity, could give more informative comparisons, and we leave this to future work. Our experiments fine-tune pretrained text to image models at $512\times512$ resolution, and training from scratch at larger scale, higher resolution or other modalities such as video was outside our compute budget. Finally, our theory describes the coefficients and the stationary solutions of the objective, and gives no convergence rate for the stochastic training process.
\FloatBarrier

\end{document}